\PassOptionsToPackage{sort}{natbib}
\documentclass[pdflatex,iicol,sn-basic]{sn-jnl}

\usepackage{amssymb,amsfonts}
\usepackage{textcomp}
\usepackage{amsmath}
\usepackage{graphicx}
\usepackage{booktabs,multirow,makecell,adjustbox}
\usepackage{algorithm}
\usepackage{algpseudocode}
\usepackage{etoolbox}
\usepackage{url}

\newenvironment{cfigure}[1][tb]{\begin{figure}[#1]}{\end{figure}}

\providecommand{\eqsep}{}\renewcommand{\eqsep}{&\qquad}
\providecommand{\eqbreak}{}\renewcommand{\eqbreak}{}
\providecommand{\eqstep}{}\renewcommand{\eqstep}{}

\providecommand{\runinhead}[1]{}\renewcommand{\runinhead}[1]{\noindent\textbf{#1}}

\providecommand{\rowgap}{}\renewcommand{\rowgap}{\addlinespace[2.5pt]}

\newcommand{\msd}[2]{\makecell{#1 \\ (#2)}}
\newsavebox{\tablebox}
\newcommand{\fittable}[2]{%
  \sbox{\tablebox}{\begin{tabular}{@{}#1@{}}#2\end{tabular}}%
  \ifdim\wd\tablebox>\textwidth
    \resizebox{\textwidth}{!}{\usebox{\tablebox}}%
  \else
    \begin{tabular*}{\textwidth}{@{\extracolsep{\fill}}#1@{}}#2\end{tabular*}%
  \fi}
\newsavebox{\tableboxB}
\newlength{\tablewidth}
\newcommand{\fittwo}[4]{%
  \sbox{\tablebox}{\begin{tabular}{@{}#1@{}}#2\end{tabular}}%
  \sbox{\tableboxB}{\begin{tabular}{@{}#3@{}}#4\end{tabular}}%
  \setlength{\tablewidth}{\textwidth}%
  \ifdim\wd\tablebox>\tablewidth \setlength{\tablewidth}{\wd\tablebox}\fi
  \ifdim\wd\tableboxB>\tablewidth \setlength{\tablewidth}{\wd\tableboxB}\fi
  \sbox{\tablebox}{\begin{tabular*}{\tablewidth}{@{\extracolsep{\fill}}#1@{}}#2\end{tabular*}}%
  \sbox{\tableboxB}{\begin{tabular*}{\tablewidth}{@{\extracolsep{\fill}}#3@{}}#4\end{tabular*}}%
  \ifdim\tablewidth>\textwidth
    \resizebox{\textwidth}{!}{\vbox{\offinterlineskip\hbox{\usebox{\tablebox}}\hbox{\usebox{\tableboxB}}}}%
  \else
    \vbox{\offinterlineskip\hbox{\usebox{\tablebox}}\hbox{\usebox{\tableboxB}}}%
  \fi}

\renewcommand{\eqsep}{\\}
\renewcommand{\eqbreak}{\\ &\quad{}}
\renewcommand{\eqstep}{\\ &}

\AtBeginDocument{\let\cite\citep}

\newenvironment{wfigure}[1][tb]{\begin{figure*}[#1]}{\end{figure*}}
\newenvironment{wtable}[1][tb]{\begin{table*}[#1]}{\end{table*}}
\newenvironment{walgorithm}[1][tb]{\begin{algorithm*}[#1]}{\end{algorithm*}}
\usepackage{stfloats}
\newcommand{\appendixstart}{\begin{appendices}
  \renewcommand{\theequation}{\thesection\arabic{equation}}%
  \renewcommand{\thetable}{\thesection.\arabic{table}}}

\begin{document}

\title[CAMP: Selection-Free Test-Time OOD Detection with Vision-Language Models]{CAMP: Selection-Free Test-Time Out-of-Distribution Detection with Vision-Language Models}

\author[1]{\fnm{Hyunwoo} \sur{Park}}\email{phwnob20@korea.ac.kr}
\author[1]{\fnm{Saerin} \sur{Lim}}\email{momo\_om@korea.ac.kr}
\author*[1]{\fnm{Seoung Bum} \sur{Kim}}\email{sbkim1@korea.ac.kr}

\affil*[1]{\orgdiv{Department of Industrial and Management Engineering}, \orgname{Korea University},
  \orgaddress{\street{145 Anam-ro, Seongbuk-gu}, \city{Seoul}, \postcode{02841}, \country{Republic of Korea}}}

\abstract{%
Out-of-distribution (OOD) detection, which identifies test samples outside the in-distribution (ID) classes, is essential for reliable open-world deployment.
Pretrained vision-language models enable zero-shot OOD detection using ID class names, and test-time methods further adapt the detector using an unlabeled test stream.
However, existing test-time methods typically update their memories or proxies using only high-confidence samples.
This selection bias overrepresents easy samples and excludes ambiguous ones, potentially limiting detection performance.
To address this issue, we propose covariance-adjusted mean-difference projection (CAMP).
Our key observation is that OOD samples shift the stream mean away from the ID mean toward the OOD feature region.
CAMP computes the stream mean with equal weights and estimates the ID mean with confidence weights, both from all recent samples.
It then adjusts their difference with the ID covariance to suppress variation within the known classes.
Finally, each sample is scored by its projection onto this adjusted direction.
CAMP requires no additional training or sample selection.
Under the ideal condition, its score can be interpreted as a least-squares linear approximation of the density ratio between the stream and ID distributions.
Across benchmarks built on ImageNet-1K, CIFAR-10, and CIFAR-100, CAMP achieved the best average performance in six of seven settings against zero-shot and test-time methods.
On the ImageNet-1K benchmark, its false positive rate at a 95\% true positive rate was 5.30\%, compared with 9.98\% for the strongest competing method.
Further analyses showed that using all samples, rather than only confidently classified ones, improves CAMP's detection performance.
}


\maketitle

\section{Introduction}\label{sec:1}

Deep neural classifiers are widely used in safety-critical applications such as autonomous driving and medical diagnosis \cite{zablocki2022explainability,perez2023performing}.
However, conventional closed-set classifiers assume that every test sample belongs to one of a predefined set of in-distribution (ID) classes.
Consequently, when presented with an out-of-distribution (OOD) sample, they may assign it to an ID class with high confidence, potentially compromising system safety \cite{hendrycks2017baseline,yang2024generalized}.
OOD detection aims to distinguish ID samples from OOD samples \cite{zhu2024rethinking}.
Conventional OOD detection methods derive OOD scores, such as maximum softmax probability (MSP), from the outputs or features of a classifier trained on ID data \cite{hendrycks2017baseline,liu2020energy,sun2022out,wang2022vim,xia2024augmenting}.
While effective, these methods require ID training data, limiting their applicability when such data are unavailable.

Recently, vision-language models (VLMs), pretrained on large-scale image-text data, have emerged as a promising alternative for zero-shot OOD detection without ID training data.
By aligning images with textual concepts in a shared embedding space, VLMs can construct an ID classifier at inference time using only the names of ID classes.
Building on this capability, maximum concept matching (MCM) detects OOD samples by matching an image embedding with the text embeddings of ID class names \cite{ming2022delving}.
However, existing zero-shot VLM-based detectors rely on frozen image-text representations and fixed text prototypes derived from predefined prompts.
Because they score test samples independently, they do not use the feature-space structure of the unlabeled test stream, potentially limiting detection performance.

Test-time OOD detection uses the unlabeled test stream to adapt an OOD detector during deployment.
Existing methods typically use the detector's confidence scores to assign pseudo-ID and pseudo-OOD labels to incoming samples and then use the selected samples to update textual proxies, visual feature memories, or decision criteria \cite{yang2025auto,zhang2026model,zhang2026activation,zhu2026ants,ye2026ttl,yang2026tins,zhang2024adaneg,yang2025oodd,tang2026cross}.
By using previously observed test samples, these methods can improve OOD detection for subsequent samples.
However, their reliance on confidence-based update policies can lead to a selection bias.
Samples that the detector classifies with high confidence are preferentially selected for detector updates, whereas ambiguous samples near the ID-OOD decision boundary are often excluded.
This selection bias causes the updated proxies or memories to overrepresent easy regions of the test stream and incompletely represent the feature-space structure, limiting OOD detection performance.
In Figure~\ref{fig:1}(a), the hard selection rule of AdaNeg yields an estimated ID mean far from the true ID mean \cite{zhang2024adaneg}.

Motivated by this selection bias, we ask whether the mixed test stream can provide a useful detection signal without first selecting samples as ID or OOD.
To this end, we propose covariance-adjusted mean-difference projection (CAMP), a selection-free test-time OOD detection method that uses feature means computed from the test stream without discarding ambiguous samples.
Our key observation is that, when the ID and OOD means differ, OOD samples shift the stream mean away from the ID mean toward the OOD mean (Figure~\ref{fig:1}(b)).
We refer to this difference between the stream mean and the ID mean as the mean difference.
We therefore hypothesize that OOD samples tend to lie further than ID samples along the direction of the mean difference.

\begin{wfigure}[tb]
  \centering
  \includegraphics[width=\linewidth]{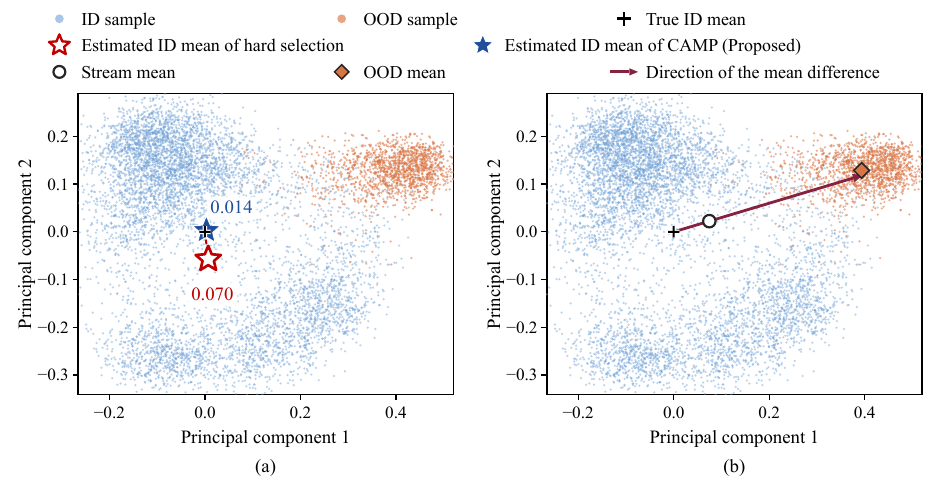}
  \caption{Estimated ID mean and the stream mean computed from the most recent 8,192 samples of the iNaturalist stream of OpenOOD ImageNet-1K.
    (a) Hard selection averages only the samples that AdaNeg accepts as ID, whereas CAMP uses all samples with confidence weights.
    The numbers indicate the distances from the estimated ID means to the true ID mean, defined as the mean of all ID test samples, in the full feature space.
    (b) The stream mean is displaced from the true ID mean toward the OOD samples.
    Both panels display the samples projected onto their first two principal components.}
  \label{fig:1}
\end{wfigure}

Because the stream mean is directly observable, obtaining the mean difference requires only an estimate of the ID mean without any knowledge of the OOD distribution.
CAMP keeps all recently observed test samples in a window and computes two means from them: the stream mean, which weights every sample equally, and a confidence-weighted mean that estimates the ID mean.
It then uses the ID covariance, estimated with the same confidence weights, to adjust the difference between these means and suppress variation inherent to ID data.
Finally, CAMP scores each sample by projecting its feature onto the covariance-adjusted mean difference.
In Figure~\ref{fig:1}(a), its estimated ID mean lies close to the true ID mean.
Further, we consider the ideal condition in which the confidence weights reproduce the mean and covariance of the ID distribution.
Under this condition, we show that the proposed projection score can be interpreted as a least-squares linear approximation of the density ratio between the stream and ID distributions.

We evaluate the proposed CAMP on the ImageNet-1K benchmark and the OpenOOD benchmarks using contrastive language-image pre-training (CLIP) \cite{huang2021mos,zhang2024openood,radford2021learning}.
Across ImageNet-1K, CIFAR-10, and CIFAR-100, CAMP achieves the best average performance against zero-shot and test-time OOD detectors in six of seven settings.
On the challenging near-OOD setting of OpenOOD ImageNet-1K, it reduces the false positive rate at a 95\% true positive rate (FPR@95) from 59.64\% to 46.05\% and improves the area under the receiver operating characteristic curve (AUROC) from 84.60\% to 90.05\% compared with the strongest competing method, TANL \cite{zhang2026activation}.
An analysis of CAMP's selection-free estimation shows that the confidence weights enable estimation of the ID statistics without labels and that using all samples, rather than only confidently classified ones, improves CAMP's detection performance.

The main contributions of this study can be summarized as follows:

\begin{itemize}
  \item We identify selection bias as a limitation of existing test-time OOD detectors.
    Confidence-based hard selection preferentially retains easy pseudo-ID/OOD samples, while excluding ambiguous samples near the ID-OOD boundary.
  \item We propose CAMP, a training-free, selection-free test-time OOD detector for pretrained VLMs.
    CAMP constructs a projection score from the covariance-adjusted difference between the stream mean and an estimated ID mean, both computed from all recent samples.
    Under the ideal condition, its score can further be interpreted as a least-squares linear approximation of the density ratio between the stream and ID distributions.
  \item We show that CAMP achieves the best average detection performance against the compared methods in six of seven benchmark settings, with particularly large gains on the near-OOD group of OpenOOD ImageNet-1K.
    Further analyses show that CAMP benefits from retaining samples that confidence-based selection would exclude, supporting the use of the full mixed stream to construct its detection score.
\end{itemize}
\section{Related Work}\label{sec:2}

Conventional OOD detectors typically derive scores from a classifier trained on ID data.
Output-based methods use classifier confidence or logit-based quantities, such as MSP and energy \cite{hendrycks2017baseline,liu2020energy}.
Feature-based methods measure the relationship between a test feature and ID feature representations, as in Mahalanobis distance, KNN, and ViM \cite{sun2022out,wang2022vim,lee2018simple}.
Although effective, these methods require ID data to train the classifier or characterize the ID feature distribution, and they do not adapt their detection criteria to the test stream after deployment.

Pretrained VLMs provide an alternative by aligning image features with textual representations in a shared embedding space, enabling OOD detection without training a task-specific classifier on downstream ID data.
MCM, a representative zero-shot method, treats the text embeddings of ID class names as prototypes and uses the MSP over image-text similarities as an ID confidence score \cite{ming2022delving}.
Subsequent studies have extended this paradigm in several directions.
GL-MCM incorporates local image features in addition to global image-text matching to improve OOD detection in multi-object scenarios \cite{miyai2025gl}.
Other methods explicitly model OOD semantics using textual concepts beyond the ID label space.
NegLabel selects semantically distant negative labels from a large lexical corpus, CSP expands the candidate concept pool with adjective-modified superclass names, and EOE generates potential outlier labels using a large language model \cite{jiang2024negative,chen2024conjugated,cao2024envisioning}.
In parallel, CLIPN and LoCoOp improve VLM-based OOD detection through additional training or few-shot prompt learning \cite{wang2023clipn,miyai2023locoop}.
Despite their differences, these methods define their textual concepts and scoring criteria before deployment.
Thus, they cannot adapt to the feature-space structure of the unlabeled test stream.

Test-time OOD detection adapts an OOD detector to an unlabeled test stream after deployment, following the broader test-time adaptation paradigm \cite{liang2025comprehensive,wang2025search}.
Early approaches, such as AUTO and AdaODD, adapted detectors built on classifiers trained on ID data, using test samples selected by their OOD scores \cite{yang2025auto,zhang2026model}.
Although these methods demonstrated the benefit of using test-stream information, they require ID training data for initialization or adaptation.

Building on zero-shot VLM-based detectors, recent methods adapt textual concepts, visual features, or both using incoming test samples.
TANL selects negative labels according to their relative activation on confidence-filtered pseudo-ID and pseudo-OOD queues, whereas ANTS uses a multimodal large language model to derive negative textual descriptions from samples identified as likely OOD \cite{zhang2026activation,zhu2026ants}.
TTL and TINS similarly learn OOD-related prompts or negative text features from threshold-selected test samples \cite{ye2026ttl,yang2026tins}.
In the visual-feature branch, AdaNeg selectively caches confident test samples to construct adaptive negative proxies, and OODD maintains a dynamic dictionary of OOD-like visual features to calibrate a base detector \cite{zhang2024adaneg,yang2025oodd}.
CoEvo jointly evolves textual and visual proxies from high-confidence test samples \cite{tang2026cross}.
These approaches commonly rely on confidence scores to decide which samples are admitted to their memories or proxy updates.
Such hard selection can lead to the selection bias discussed in Section~\ref{sec:1}, causing the updated memories or proxies to incompletely represent the feature-space structure of the test stream.
In contrast, the proposed CAMP retains every sample in a recent window and replaces hard selection with the stream mean and a confidence-weighted estimation of the ID mean.
\section{Preliminaries}\label{sec:3}

\subsection{Problem Statement}\label{sec:3.1}

Let $\mathcal{X}$ be the image space and $\mathcal{Y} = \{y_1, \ldots, y_C\}$ be the ID label space, whose elements are the names of the $C$ classes to be recognized.
A test sample $x \in \mathcal{X}$ is ID if it belongs to one of these classes and OOD otherwise.
ID and OOD samples follow the distributions $\mathcal{D}_{\mathrm{ID}}$ and $\mathcal{D}_{\mathrm{OOD}}$, respectively, over $\mathcal{X}$.
OOD detection scores every sample with a function $S$ and rejects the samples whose score falls below a threshold as follows:
\begin{equation}
  \label{eq:1}
  G_{\gamma}(x) =
  \begin{cases}
    \mathrm{ID}, & \text{if }S(x) \ge \gamma, \\
    \mathrm{OOD}, & \text{otherwise},
  \end{cases}
\end{equation}
where $G_{\gamma}$ is the detector, $\gamma \in \mathbb{R}$ is the threshold, and a larger score indicates an ID sample \cite{hendrycks2017baseline,zhu2024rethinking}.

Test-time OOD detection updates the scoring function with the test samples that have already arrived, which are unlabeled \cite{yang2025auto,zhang2026model}.
The test samples form a test stream that is processed in batches.
The stream follows the mixture $(1-\pi)\mathcal{D}_{\mathrm{ID}}+\pi \mathcal{D}_{\mathrm{OOD}}$, where the OOD ratio $\pi$ is unknown.
CAMP scores each batch only with the samples of the preceding batches.
Hence, no sample affects its own score.

\subsection{Zero-Shot OOD Detection with CLIP}\label{sec:3.2}

CLIP maps images and sentences into a shared embedding space using an image encoder $f_{\mathrm{img}}$ and a text encoder $f_{\mathrm{txt}}$.
For a test image $x$ and each ID class $c$, the image feature and the text prototype are defined as the following unit-norm embeddings:
\begin{equation}
  \label{eq:2}
  \begin{aligned}
    v(x) &= \frac{f_{\mathrm{img}}(x)}{\|f_{\mathrm{img}}(x)\|} \in \mathbb{R}^D, \eqsep
    t_c &= \frac{f_{\mathrm{txt}}(\rho(y_c))}{\|f_{\mathrm{txt}}(\rho(y_c))\|}, \quad c = 1, \ldots, C,
  \end{aligned}
\end{equation}
where $\rho(y_c)$ inserts the class name $y_c$ into a prompt template, $\|\cdot\|$ denotes the Euclidean norm, and $D$ is the dimension of the embedding space.
The prototypes are computed once before testing.
The zero-shot class probabilities, prediction, and confidence are obtained as follows:
\begin{equation}
  \label{eq:3}
  \begin{aligned}
    \hat{p}_c(x) &= \frac{\exp(v(x)^{\top}t_c/\tau)}{\sum_{c' = 1}^C \exp(v(x)^{\top}t_{c'}/\tau)}, \\
    \hat{y}(x) &= \arg \max_c \hat{p}_c(x), \quad \hat{p}(x) = \max_c \hat{p}_c(x),
  \end{aligned}
\end{equation}
where $\tau > 0$ is the temperature.
MCM uses the confidence $\hat{p}(x)$, the MSP of the zero-shot classifier, as the score $S$ in Equation~\eqref{eq:1} \cite{ming2022delving}.
\section{Proposed Method}\label{sec:4}

\subsection{Overall Framework}\label{sec:4.1}

CAMP processes the test stream batch by batch using the frozen CLIP model described in Section~\ref{sec:3.2}.
It requires no ID training data, additional training, or test-time optimization.
For each sample $x$, CAMP uses only the image feature $v(x)$, the zero-shot confidence $\hat{p}(x)$, and the zero-shot prediction $\hat{y}(x)$ (Equations~\eqref{eq:2} and \eqref{eq:3}).
CAMP stores the outputs of all test samples without confidence-based selection, retaining at most the $N$ most recent samples in a window.
Let $n \le N$ be the number of samples currently in the window, and let $v_i$, $\hat{p}_i$, and $\hat{y}_i$ denote the stored outputs of the $i$-th sample ($i = 1, \ldots, n$).
After scoring an entire batch, CAMP adds its outputs to the window and removes the oldest samples as needed using a first-in, first-out policy.

Using the window updated after the preceding batch, CAMP computes OOD scores in three steps, as illustrated in Figure~\ref{fig:2}.
First, it computes two means of the same window that differ only in their weights.
The stream mean weights every sample equally, whereas the ID mean is estimated with confidence weights.
The ID covariance is estimated with the same weights (Section~\ref{sec:4.2}).
Second, CAMP computes the mean difference between the two means and adjusts it with the ID covariance (Section~\ref{sec:4.3}).
This mean difference captures the shift of the stream mean caused by the OOD samples.
The covariance adjustment downweights directions with large within-ID variation.
Third, CAMP scores each sample $x$ in the current batch by its projection onto the covariance-adjusted mean difference (Section~\ref{sec:4.4}).
Samples farther along this direction are considered more likely to be OOD and receive lower scores.
Section~\ref{sec:4.5} provides an interpretation of this score under the ideal condition.

\subsection{Estimation of the ID Mean and Covariance}\label{sec:4.2}

The stream mean is the unweighted mean of the samples in the window, defined as follows:
\begin{equation}
  \label{eq:4}
  \mu_{\mathrm{stream}} = \frac{1}n\sum_{i = 1}^n v_i.
\end{equation}

\begin{wfigure}[tb]
  \centering
  \includegraphics[width=\linewidth]{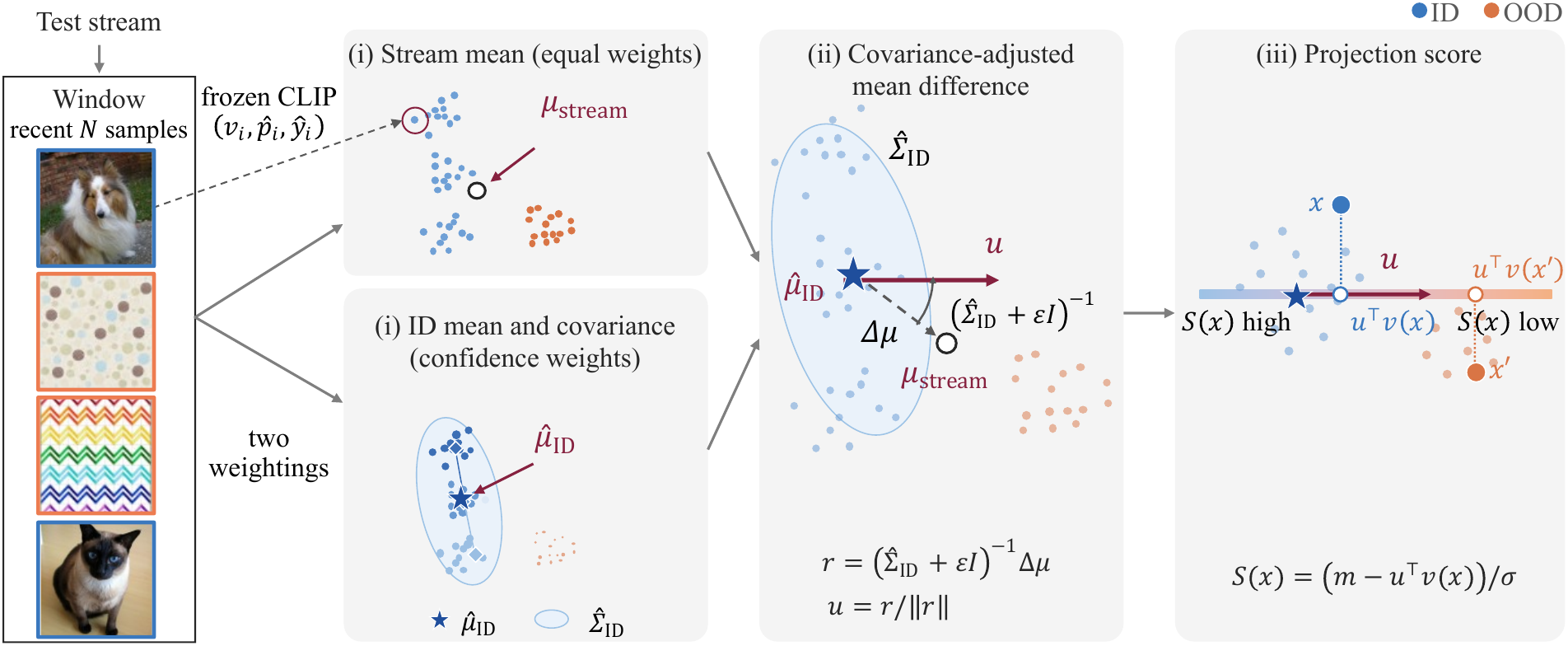}
  \caption{Overall framework of CAMP.
    The window stores the most recent $N$ test samples.
    The stream mean assigns equal weight to every sample, whereas the ID mean and covariance are estimated using confidence weights on the same samples.
    Each sample of the current batch is scored by its projection onto the covariance-adjusted mean difference.
    Because both means use every sample in the window, CAMP requires no confidence-based selection.}
  \label{fig:2}
\end{wfigure}

The ID mean cannot be computed in the same way because the samples in the window are unlabeled.
CAMP therefore estimates the ID mean by weighting the samples in the window according to their zero-shot outputs.
Following Equation~\eqref{eq:3}, the prediction $\hat{y}_i$ serves as the pseudo-label of sample $i$.
We use the zero-shot confidence $\hat{p}_i$ as a soft weight because ID samples typically receive higher confidence than OOD samples \cite{ming2022delving}.
The weight of each sample is proportional to its confidence divided by the total confidence of all samples with the same pseudo-label, as follows:
\begin{equation}
  \label{eq:5}
  w_i = \frac{1}K\cdot \frac{\hat{p}_i}{\sum_{j:\hat{y}_j = \hat{y}_i} \hat{p}_j},
\end{equation}
where $K$ is the number of ID classes predicted for at least one sample in the window.
These weights play two roles: confidence weighting and class balancing.
Within each pseudo-label group, lower-confidence samples contribute less to the estimate, reflecting their lower reliability as ID evidence.
The weights are also normalized so that each predicted class contributes equally to the ID mean, preventing classes with more assigned samples from dominating the estimate.
With these weights, the ID mean and covariance are estimated as follows:
\begin{equation}
  \label{eq:6}
  \begin{aligned}
    \hat{\mu}_{\mathrm{ID}} &= \sum_{i = 1}^n w_iv_i, \eqsep
    \hat{\Sigma}_{\mathrm{ID}} &= \sum_{i = 1}^n w_i(v_i-\hat{\mu}_{\mathrm{ID}})(v_i-\hat{\mu}_{\mathrm{ID}})^{\top}.
  \end{aligned}
\end{equation}

\subsection{Covariance-Adjusted Mean Difference}\label{sec:4.3}

The mean difference is the difference between the two means as follows:
\begin{equation}
  \label{eq:7}
  \Delta \mu = \mu_{\mathrm{stream}}-\hat{\mu}_{\mathrm{ID}}.
\end{equation}

Suppose that the window contains OOD samples at the ratio $\pi$ and $\hat{\mu}_{\mathrm{ID}}$ equals the true mean of its ID samples.
Then $\mu_{\mathrm{stream}} = (1-\pi)\hat{\mu}_{\mathrm{ID}}+\pi \mu_{\mathrm{OOD}}$, where $\mu_{\mathrm{OOD}}$ is the mean of the OOD samples in the window.
Hence, $\Delta \mu = \pi(\mu_{\mathrm{OOD}}-\hat{\mu}_{\mathrm{ID}})$.
That is, the mean difference points from the ID mean toward the OOD mean, and its norm is proportional to the OOD ratio.
This is the observation stated in Section~\ref{sec:1}.

However, the ID features may vary more in some directions than in others.
A mean difference along a high-variance direction may reflect ordinary ID variation, whereas a difference of the same magnitude along a low-variance direction is less likely to arise from ID variation alone.
Consequently, CAMP adjusts the mean difference with the ID covariance as follows:
\begin{equation}
  \label{eq:8}
  r = (\hat{\Sigma}_{\mathrm{ID}}+\varepsilon I)^{-1}\Delta \mu,
\end{equation}
where $I$ is the $D\times D$ identity matrix and $\varepsilon > 0$ is a ridge constant.
The vector $r$ is the covariance-adjusted mean difference.
Along each eigenvector of $\hat{\Sigma}_{\mathrm{ID}}$, Equation~\eqref{eq:8} divides the component of $\Delta \mu$ by the ID variance in that direction plus $\varepsilon$.
Hence, directions of large ID variance are attenuated, and directions of small ID variance receive greater relative weight.
The ridge constant keeps every divisor positive, even when the ID variance is zero in some direction, which happens whenever $n \le D$.
Hence, each component retains its sign, and $r$ stays on the side toward which the stream mean moves.
The norm of $r$ changes with the OOD ratio and $\varepsilon$, but it scales the projections of all samples equally and does not change their ranking.
CAMP therefore uses only the unit direction of $r$ as follows:
\begin{equation}
  \label{eq:9}
  u = \frac{r}{\|r\|}.
\end{equation}

\subsection{Projection Score}\label{sec:4.4}

CAMP scores each sample $x$ of the current batch by its projection onto $u$.
Because $u$ is recomputed for every batch, projections from different batches may not be directly comparable under the single threshold in Equation~\eqref{eq:1}.
Hence, CAMP standardizes the projection with the window samples as follows:
\begin{equation}
  \label{eq:10}
  S(x) = \frac{m-u^{\top}v(x)}\sigma,
\end{equation}
where $m$ and $\sigma$ are the mean and the standard deviation of $u^{\top}v_i$ over the window samples.
The standardization does not change the ranking within a batch.
The sign is chosen to follow the convention in Equation~\eqref{eq:1} in which a larger score indicates that a sample is more likely to be ID.
Hence, a sample farther along $u$ receives a lower score, as hypothesized in Section~\ref{sec:1}.
CAMP outputs $S(x)$ together with the zero-shot prediction $\hat{y}(x)$.

The covariance estimate is unreliable before sufficient samples have accumulated in the window.
CAMP uses Equation~\eqref{eq:10} only after the window holds at least $N_{\min}$ samples.
Section~\ref{sec:5.3.4} examines how many samples are needed to estimate the direction reliably.
During warm-up, CAMP uses the logit of the MCM score, $\log(\hat{p}(x)/(1-\hat{p}(x)))$, standardized over the window.
Algorithm~\ref{alg:1} summarizes the scoring procedure of CAMP.

\subsection{Density-Ratio Interpretation}\label{sec:4.5}

The score $S(x)$ of Equation~\eqref{eq:10} can be interpreted as a least-squares linear approximation of the density ratio between the stream and ID distributions.
Let $\mu_{\mathrm{ID}}$ and $\Sigma_{\mathrm{ID}}$ denote the mean and covariance of $v$ under $\mathcal{D}_{\mathrm{ID}}$, and let $\mu_{\mathrm{stream}}$ denote its mean under the stream.
This interpretation assumes the ideal condition in which the window reproduces the stream mean and the weights $w_i$ reproduce the mean and covariance of the ID distribution.
Let $p_{\mathrm{ID}}$ and $p_{\mathrm{OOD}}$ be the densities of $v$ under $\mathcal{D}_{\mathrm{ID}}$ and $\mathcal{D}_{\mathrm{OOD}}$, respectively.

\begin{walgorithm}[tb]
  \caption{CAMP scoring of one test stream}\label{alg:1}
  \begin{algorithmic}[1]
    \Statex \textbf{Input:} batches of the test stream
    \Statex \textbf{Model:} frozen CLIP encoders $f_{\mathrm{img}}$ and $f_{\mathrm{txt}}$; text prototypes $t_1, \ldots, t_C$; temperature $\tau$
    \Statex \textbf{Hyperparameters:} window size $N$; warm-up length $N_{\min}$; ridge constant $\varepsilon$
    \Statex \textbf{Output:} $\hat{y}(x)$ and $S(x)$ for every sample $x$
    \State Initialize the window as empty.
    \State for each batch $B$ of the test stream do
    \State \quad{}\quad{}for each $x \in B$ do compute $v(x)$, $\hat{y}(x)$, and $\hat{p}(x)$ by Equations~\eqref{eq:2} and \eqref{eq:3}.
    \State \quad{}\quad{}$n \leftarrow$ number of samples in the window.
    \State \quad{}\quad{}if $n \ge N_{\min}$ then
    \State \quad{}\quad{}\quad{}\quad{}Compute $\mu_{\mathrm{stream}}$, $w_i$, $\hat{\mu}_{\mathrm{ID}}$, and $\hat{\Sigma}_{\mathrm{ID}}$ by Equations~\eqref{eq:4}, \eqref{eq:5}, and \eqref{eq:6}.
    \State \quad{}\quad{}\quad{}\quad{}Compute $\Delta \mu$, $r$, and $u$ by Equations~\eqref{eq:7}, \eqref{eq:8}, and \eqref{eq:9}, and $m$ and $\sigma$ over the window.
    \State \quad{}\quad{}\quad{}\quad{}for each $x \in B$ do compute $S(x)$ by Equation~\eqref{eq:10}.
    \State \quad{}\quad{}else
    \State \quad{}\quad{}\quad{}\quad{}for each $x \in B$ do set $S(x)$ to the logit of $\hat{p}(x)$, standardized if $n > 0$.
    \State \quad{}\quad{}end if
    \State \quad{}\quad{}Output $\hat{y}(x)$ and $S(x)$ for all $x \in B$.
    \State \quad{}\quad{}Add the samples of $B$ to the window and remove the oldest samples beyond $N$.
    \State end for
  \end{algorithmic}
\end{walgorithm}

\runinhead{Optimal ranking.} With frozen CLIP features, a detector uses the feature $v$ to decide whether a sample is ID or OOD.
The likelihood ratio $p_{\mathrm{OOD}}(v)/p_{\mathrm{ID}}(v)$ provides the best ranking of the samples \cite{neyman1933problem}.
However, this ratio cannot be evaluated because the true ID and OOD distributions are unknown.
Instead, we observe the mixed test stream of Section~\ref{sec:3.1}, whose density is modeled as $p_{\mathrm{stream}} = (1-\pi)p_{\mathrm{ID}}+\pi p_{\mathrm{OOD}}$.
By rewriting $p_{\mathrm{OOD}}(v)$ in terms of $p_{\mathrm{stream}}(v)$ and $p_{\mathrm{ID}}(v)$, we can express the likelihood ratio as follows:
\begin{equation}
  \label{eq:11}
  \frac{p_{\mathrm{OOD}}(v)}{p_{\mathrm{ID}}(v)} = \frac{1}\pi\left(\frac{p_{\mathrm{stream}}(v)}{p_{\mathrm{ID}}(v)}-(1-\pi)\right).
\end{equation}

Because $\pi$ is shared across all test samples, ranking by the density ratio $p_{\mathrm{stream}}(v)/p_{\mathrm{ID}}(v)$ is optimal for any $\pi > 0$ \cite{blanchard2010semi}.
Although this density ratio avoids the unobserved OOD density, the ratio itself is still unknown.

\runinhead{Linear approximation.} A least-squares fit of the density ratio requires only expectations over the numerator and denominator distributions, rather than the ratio itself.
Using this property, CAMP can be understood as modeling the density ratio with a linear function $f(v) = \alpha +\beta^{\top}(v-\mu_{\mathrm{ID}})$.
Following unconstrained least-squares importance fitting, we fit $\alpha$ and $\beta$ by minimizing the squared error averaged over the ID distribution, with a ridge penalty on $\beta$ \cite{kanamori2009least}:
\begin{equation}
  \label{eq:12}
  \frac{1}{2}\mathbb{E}_{\mathrm{ID}}\left[ {\left(f(v)-\frac{p_{\mathrm{stream}}(v)}{p_{\mathrm{ID}}(v)}\right)}^2 \right]+\frac{\varepsilon}{2}\|\beta \|^2,
\end{equation}
where $\mathbb{E}_{\mathrm{ID}}$ denotes the expectation over $\mathcal{D}_{\mathrm{ID}}$.
Averaging over the ID distribution cancels the ID density in the denominator of the ratio.
Up to a constant, Equation~\eqref{eq:12} therefore equals the following objective, in which the unknown ratio no longer appears (Appendix~\ref{sec:A.2}):
\begin{equation}
  \label{eq:13}
  \begin{split}
    J(\alpha, \beta) &= \frac{1}{2}\mathbb{E}_{\mathrm{ID}}[f(v)^2]-\mathbb{E}_{\mathrm{stream}}[f(v)] \eqbreak
    +\frac{\varepsilon}{2}\|\beta\|^2,
  \end{split}
\end{equation}
where $\mathbb{E}_{\mathrm{stream}}$ denotes the expectation over the stream.
The first term keeps $f$ small on the ID distribution, and the second term raises $f$ on the stream.
When optimization is unrestricted over square-integrable functions, the sum of these two terms is minimized by the density ratio itself.

\runinhead{Proposition 1.} The unique minimizer of Equation~\eqref{eq:13} is as follows:
\begin{equation}
  \label{eq:14}
  \alpha = 1, \ \beta = (\Sigma_{\mathrm{ID}}+\varepsilon I{)}^{-1}(\mu_{\mathrm{stream}}-\mu_{\mathrm{ID}}).
\end{equation}

The solution depends on the ID distribution only through its mean and covariance.
Under the ideal condition, $\beta$ equals $r$ of Equation~\eqref{eq:8}.
In this case, CAMP obtains this fit without estimating the density ratio at any sample.
Proposition 1 shows that the covariance adjustment of Section~\ref{sec:4.3} is part of the least-squares solution.
With this solution, the fitted ratio at a sample $x$ of the current batch is $1+r^{\top}(v(x)-\mu_{\mathrm{ID}})$.
The fitted ratio depends on $v(x)$ only through the projection $u^{\top}v(x)$ and increases with it, whereas $S(x)$ in Equation~\eqref{eq:10} decreases with it.
Consequently, a higher score indicates a smaller fitted ratio.
The projection score ranks the samples in reverse order of the fitted ratio without separating the window into ID and OOD samples.
Appendix~\ref{app:A} provides the full proof of Proposition 1.

\runinhead{Conditions.} This approximation relies on three conditions.
First, the OOD samples must shift the stream mean sufficiently.
The density ratio is constant when $\pi = 0$, and $\Delta \mu$ must exceed its estimation error in a finite window.
Section~\ref{sec:5.3.5} examines this condition by varying the OOD ratio.
Second, the weights $w_i$ must reproduce the ID mean and covariance, as assumed above.
Section~\ref{sec:5.3.1} measures how closely they do.
Confidently predicted OOD samples and a strong class imbalance among the ID samples violate this condition.
Third, the linear model captures only the linear component of the density ratio.
OOD samples on opposite sides of the ID distribution cancel in $\Delta \mu$.
\section{Experiments}\label{sec:5}

\subsection{Experimental Setup}\label{sec:5.1}

We evaluated CAMP on four benchmarks.
The main experiments in Sections~\ref{sec:5.2}, \ref{sec:5.3}, and \ref{sec:5.4} use two ImageNet-1K benchmarks.
Both use ImageNet-1K \cite{russakovsky2015imagenet} as the ID dataset.
The first is the ImageNet-1K benchmark, whose OOD datasets are the subsets of iNaturalist \cite{vanhorn2018inaturalist}, SUN \cite{xiao2010sun}, Places \cite{zhou2018places}, and Textures \cite{cimpoi2014describing} selected to exclude the ImageNet-1K classes \cite{huang2021mos}.
The second is the ImageNet-1K benchmark of OpenOOD, which divides the OOD datasets into near-OOD and far-OOD groups according to their detection difficulty \cite{zhang2024openood}.
Its near-OOD datasets are SSB-hard \cite{vaze2022open} and NINCO \cite{bitterwolf2023or}, and its far-OOD datasets are iNaturalist, Textures, and OpenImage-O \cite{wang2022vim}.
Section~\ref{sec:5.5} reports the results on the CIFAR-10 and CIFAR-100 \cite{krizhevsky2009learning} benchmarks of OpenOOD \cite{zhang2024openood}.
Each OOD dataset forms its own test stream with the whole ID test set, shuffled with a random seed.
The OOD ratio $\pi$ of these streams ranges from 10.1\% to 52.1\% on ImageNet-1K and from 38.5\% to 88.6\% on CIFAR (Appendix~\ref{app:B}).
Sections~\ref{sec:5.6} and \ref{sec:5.7} report the results with other CLIP backbones and the computational cost of CAMP.

We compared CAMP with three zero-shot methods, MCM, NegLabel, and CSP, and four test-time methods, AdaNeg, OODD, CoEvo, and TANL \cite{ming2022delving,zhang2026activation,zhang2024adaneg,yang2025oodd,tang2026cross,jiang2024negative,chen2024conjugated}.
All compared methods were rerun on the same streams with their released code and reported hyperparameters.
Every method used the same batches as the proposed CAMP and the same setting on every benchmark and backbone, except that AdaNeg used 70,000 negative labels on CIFAR as in its paper \cite{zhang2024adaneg}.
OODD was built on NegLabel.
As in their released code, the test-time methods updated their memories with the current batch before scoring it, whereas CAMP scored each batch only with the preceding batches (Section~\ref{sec:3.1}).

We report FPR@95 and AUROC for each OOD dataset and their average over each group.
FPR@95 is the fraction of ID samples rejected at the threshold that detects 95\% of the OOD samples, following the OpenOOD evaluator \cite{zhang2024openood}.
The MCM paper instead sets the threshold to accept 95\% of the ID samples \cite{ming2022delving}.
Hence, FPR@95 can differ from the values reported in the papers of the compared methods, whereas AUROC does not depend on this choice.
Unless otherwise specified, all methods used the frozen CLIP ViT-B/16 \cite{radford2021learning}.
CAMP used the window size $N = 8{, }192$, the warm-up length $N_{\min} = 512$, and the ridge constant $\varepsilon = {10}^{-3}$ for all benchmarks, with batches of 256 for ImageNet-1K and 200 for CIFAR.
CAMP computed the probabilities in Equation~\eqref{eq:3} with the temperature learned by CLIP.
Every result is the mean over three random seeds (0, 1, and 42).

\subsection{Main Results}\label{sec:5.2}

To examine the effectiveness of CAMP in OOD detection, we compared it with existing methods on the ImageNet-1K and OpenOOD ImageNet-1K benchmarks (Tables~\ref{tab:1} and \ref{tab:2}).
As shown in Table~\ref{tab:1}, CAMP achieved the lowest average FPR@95 of 5.30\% and the highest average AUROC of 98.67\%, compared with 9.98\% and 97.79\% for TANL.
CAMP nearly halved the average ID false rejection rate at 95\% OOD recall while improving overall ID--OOD ranking.
The improvement in average FPR@95 came mainly from Places and Textures, where CAMP achieved FPR@95 values of 7.94\% and 8.35\%, respectively.
Every zero-shot method had its two highest FPR@95 values on these datasets, indicating greater difficulty in retaining ID samples at high OOD recall.
The competing test-time methods reduced false rejection, but their FPR@95 values remained above 14\% on both datasets.
CAMP instead uses the covariance-adjusted mean difference direction as an OOD detection signal that the compared methods do not explicitly exploit.
This different perspective may help explain its gains on Places and Textures.
On iNaturalist and SUN, where the strongest competing methods already had low false rejection rates, CAMP remained within 0.4 percentage points of the best FPR@95 without using negative labels.

To investigate whether CAMP remains effective when ID and OOD samples are difficult to distinguish, we evaluated it on the near-OOD and far-OOD groups of the OpenOOD ImageNet-1K benchmark.
As shown in Table~\ref{tab:2}, CAMP achieved the best average FPR@95 and AUROC in both groups, with larger absolute gains on near-OOD.
On near-OOD, CAMP reduced the average FPR@95 from 59.64\% for TANL to 46.05\%.
This gain came from SSB-hard, where CAMP reduced TANL's FPR@95 from 62.47\% to 25.21\%.
At 95\% OOD recall, every competing method still rejected more than half of the ID samples on this dataset.
SSB-hard consists of ImageNet-21K classes that are semantically closest to the ImageNet-1K classes \cite{vaze2022open}.
For these semantically close classes, confidence-based hard selection may favor easily distinguished samples and leave ambiguous samples underrepresented in the memories used for adaptation.
CAMP instead estimates the stream and ID statistics from all recent samples and constructs its score from the covariance-adjusted mean difference.
This use of the full window may help CAMP capture distributional information that is poorly represented by confidence-selected samples.

\begin{wtable}[tb]
  \centering
  \caption{Results of CAMP and comparison methods on the ImageNet-1K benchmark with iNaturalist, SUN, Places, and Textures as OOD datasets (\%).
    Each value is the mean over three random seeds, with the standard deviation in parentheses.
    The seeds vary only the sample order within each test stream, so zero-shot methods, which are unaffected by sample order, have zero standard deviation.
    Bold and underlined values indicate the best and second-best results in each column, respectively.
    Lower FPR@95 and higher AUROC indicate better performance.}
  \label{tab:1}
  \footnotesize\setlength{\tabcolsep}{3pt}
  \fittable{lcccccccccc}{
    \toprule
    \multirow{2}{*}{Method}
      & \multicolumn{2}{c}{iNaturalist}
      & \multicolumn{2}{c}{SUN}
      & \multicolumn{2}{c}{Places}
      & \multicolumn{2}{c}{Textures}
      & \multicolumn{2}{c}{Average}
      \\
    \cmidrule(lr){2-3} \cmidrule(lr){4-5} \cmidrule(lr){6-7} \cmidrule(lr){8-9} \cmidrule(lr){10-11}
      & FPR@95$\downarrow$            & AUROC$\uparrow$
      & FPR@95$\downarrow$            & AUROC$\uparrow$
      & FPR@95$\downarrow$            & AUROC$\uparrow$
      & FPR@95$\downarrow$            & AUROC$\uparrow$
      & FPR@95$\downarrow$            & AUROC$\uparrow$
      \\
    \midrule
    \multicolumn{11}{c}{\textit{Zero-shot methods}} \\
    MCM \cite{ming2022delving}
      & \msd{29.38}{0.00}             & \msd{91.73}{0.00}
      & \msd{33.51}{0.00}             & \msd{91.42}{0.00}
      & \msd{47.56}{0.00}             & \msd{87.91}{0.00}
      & \msd{49.64}{0.00}             & \msd{86.52}{0.00}
      & \msd{40.02}{0.00}             & \msd{89.40}{0.00}
      \\
    \rowgap
    NegLabel \cite{jiang2024negative}
      & \msd{1.28}{0.00}              & \msd{99.52}{0.00}
      & \msd{21.54}{0.00}             & \msd{95.43}{0.00}
      & \msd{38.67}{0.00}             & \msd{92.13}{0.00}
      & \msd{38.18}{0.00}             & \msd{91.11}{0.00}
      & \msd{24.92}{0.00}             & \msd{94.55}{0.00}
      \\
    \rowgap
    CSP \cite{chen2024conjugated}
      & \msd{0.93}{0.00}              & \msd{99.62}{0.00}
      & \msd{16.44}{0.00}             & \msd{96.59}{0.00}
      & \msd{37.99}{0.00}             & \msd{92.70}{0.00}
      & \msd{32.99}{0.00}             & \msd{94.14}{0.00}
      & \msd{22.09}{0.00}             & \msd{95.76}{0.00}
      \\
    \midrule
    \multicolumn{11}{c}{\textit{Test-time methods}} \\
    AdaNeg \cite{zhang2024adaneg}
      & \msd{0.69}{0.11}              & \msd{99.71}{0.01}
      & \msd{11.51}{0.86}             & \msd{97.18}{0.08}
      & \msd{34.10}{0.64}             & \msd{94.13}{0.05}
      & \msd{28.72}{1.61}             & \msd{94.78}{0.14}
      & \msd{18.76}{0.45}             & \msd{96.45}{0.04}
      \\
    \rowgap
    OODD \cite{yang2025oodd}
      & \msd{0.65}{0.02}              & \msd{\underline{99.81}}{0.00}
      & \msd{12.58}{0.15}             & \msd{97.10}{0.01}
      & \msd{37.53}{0.38}             & \msd{92.64}{0.01}
      & \msd{18.83}{0.31}             & \msd{95.36}{0.04}
      & \msd{17.39}{0.18}             & \msd{96.23}{0.01}
      \\
    \rowgap
    CoEvo \cite{tang2026cross}
      & \msd{\textbf{0.43}}{0.06}     & \msd{99.79}{0.01}
      & \msd{4.95}{0.91}              & \msd{98.43}{0.47}
      & \msd{26.43}{0.57}             & \msd{95.61}{0.06}
      & \msd{16.85}{2.34}             & \msd{96.71}{0.37}
      & \msd{12.17}{0.76}             & \msd{97.63}{0.20}
      \\
    \rowgap
    TANL \cite{zhang2026activation}
      & \msd{\underline{0.45}}{0.01}  & \msd{\textbf{99.84}}{0.01}
      & \msd{\textbf{3.81}}{0.03}     & \msd{\textbf{98.97}}{0.03}
      & \msd{\underline{21.33}}{0.35} & \msd{\underline{95.62}}{0.04}
      & \msd{\underline{14.32}}{0.84} & \msd{\underline{96.74}}{0.09}
      & \msd{\underline{9.98}}{0.13}  & \msd{\underline{97.79}}{0.02}
      \\
    \rowgap
    CAMP (Proposed)
      & \msd{0.81}{0.06}              & \msd{99.75}{0.02}
      & \msd{\underline{4.11}}{0.05}  & \msd{\underline{98.77}}{0.04}
      & \msd{\textbf{7.94}}{0.14}     & \msd{\textbf{98.02}}{0.06}
      & \msd{\textbf{8.35}}{0.51}     & \msd{\textbf{98.15}}{0.05}
      & \msd{\textbf{5.30}}{0.15}     & \msd{\textbf{98.67}}{0.03}
      \\
    \bottomrule
  }
\end{wtable}
\begin{wtable}[tb]
  \centering
  \caption{Results of CAMP and comparison methods on the OpenOOD ImageNet-1K benchmark with SSB-hard and NINCO as near-OOD datasets and iNaturalist, Textures, and OpenImage-O as far-OOD datasets (\%).
    Each value is the mean over three random seeds, with the standard deviation in parentheses.
    The seeds vary only the sample order within each test stream, so zero-shot methods, which are unaffected by sample order, have zero standard deviation.
    Bold and underlined values indicate the best and second-best results in each column, respectively.
    Lower FPR@95 and higher AUROC indicate better performance.}
  \label{tab:2}
  \footnotesize\setlength{\tabcolsep}{3pt}
  \fittable{lcccccccccccccc}{
    \toprule
    \multirow{3}{*}{Method}
      & \multicolumn{6}{c}{Near-OOD}
      & \multicolumn{8}{c}{Far-OOD}
      \\
    \cmidrule(lr){2-7} \cmidrule(lr){8-15}
      & \multicolumn{2}{c}{SSB-hard}
      & \multicolumn{2}{c}{NINCO}
      & \multicolumn{2}{c}{Average}
      & \multicolumn{2}{c}{iNaturalist}
      & \multicolumn{2}{c}{Textures}
      & \multicolumn{2}{c}{OpenImage-O}
      & \multicolumn{2}{c}{Average}
      \\
    \cmidrule(lr){2-3} \cmidrule(lr){4-5} \cmidrule(lr){6-7} \cmidrule(lr){8-9} \cmidrule(lr){10-11} \cmidrule(lr){12-13} \cmidrule(lr){14-15}
      & \makecell{FPR@95 \\ $\downarrow$} & \makecell{AUROC \\ $\uparrow$}
      & \makecell{FPR@95 \\ $\downarrow$} & \makecell{AUROC \\ $\uparrow$}
      & \makecell{FPR@95 \\ $\downarrow$} & \makecell{AUROC \\ $\uparrow$}
      & \makecell{FPR@95 \\ $\downarrow$} & \makecell{AUROC \\ $\uparrow$}
      & \makecell{FPR@95 \\ $\downarrow$} & \makecell{AUROC \\ $\uparrow$}
      & \makecell{FPR@95 \\ $\downarrow$} & \makecell{AUROC \\ $\uparrow$}
      & \makecell{FPR@95 \\ $\downarrow$} & \makecell{AUROC \\ $\uparrow$}
      \\
    \midrule
    \multicolumn{15}{c}{\textit{Zero-shot methods}} \\
    MCM \cite{ming2022delving}
      & \msd{85.40}{0.00}                 & \msd{64.39}{0.00}
      & \msd{68.78}{0.00}                 & \msd{73.71}{0.00}
      & \msd{77.09}{0.00}                 & \msd{69.05}{0.00}
      & \msd{29.40}{0.00}                 & \msd{91.72}{0.00}
      & \msd{44.81}{0.00}                 & \msd{87.72}{0.00}
      & \msd{35.44}{0.00}                 & \msd{90.71}{0.00}
      & \msd{36.55}{0.00}                 & \msd{90.05}{0.00}
      \\
    \rowgap
    NegLabel \cite{jiang2024negative}
      & \msd{75.84}{0.00}                 & \msd{72.76}{0.00}
      & \msd{\underline{60.14}}{0.00}     & \msd{77.91}{0.00}
      & \msd{67.99}{0.00}                 & \msd{75.33}{0.00}
      & \msd{1.29}{0.00}                  & \msd{99.51}{0.00}
      & \msd{34.96}{0.00}                 & \msd{91.91}{0.00}
      & \msd{34.24}{0.00}                 & \msd{93.35}{0.00}
      & \msd{23.50}{0.00}                 & \msd{94.92}{0.00}
      \\
    \rowgap
    CSP \cite{chen2024conjugated}
      & \msd{76.85}{0.00}                 & \msd{72.27}{0.00}
      & \msd{62.89}{0.00}                 & \msd{77.75}{0.00}
      & \msd{69.87}{0.00}                 & \msd{75.01}{0.00}
      & \msd{0.93}{0.00}                  & \msd{99.62}{0.00}
      & \msd{24.87}{0.00}                 & \msd{94.95}{0.00}
      & \msd{30.63}{0.00}                 & \msd{\underline{93.90}}{0.00}
      & \msd{18.81}{0.00}                 & \msd{96.16}{0.00}
      \\
    \midrule
    \multicolumn{15}{c}{\textit{Test-time methods}} \\
    AdaNeg \cite{zhang2024adaneg}
      & \msd{74.71}{0.04}                 & \msd{74.87}{0.32}
      & \msd{61.66}{0.07}                 & \msd{78.14}{0.06}
      & \msd{68.19}{0.02}                 & \msd{76.50}{0.19}
      & \msd{0.60}{0.07}                  & \msd{99.73}{0.01}
      & \msd{21.43}{1.38}                 & \msd{95.80}{0.18}
      & \msd{\underline{29.77}}{0.49}     & \msd{93.85}{0.09}
      & \msd{17.27}{0.38}                 & \msd{96.46}{0.06}
      \\
    \rowgap
    OODD \cite{yang2025oodd}
      & \msd{82.24}{0.35}                 & \msd{72.08}{0.13}
      & \msd{72.10}{0.86}                 & \msd{79.54}{0.17}
      & \msd{77.17}{0.26}                 & \msd{75.81}{0.07}
      & \msd{0.65}{0.01}                  & \msd{\underline{99.81}}{0.00}
      & \msd{17.66}{0.17}                 & \msd{95.69}{0.02}
      & \msd{69.43}{0.10}                 & \msd{89.05}{0.05}
      & \msd{29.25}{0.09}                 & \msd{94.85}{0.02}
      \\
    \rowgap
    CoEvo \cite{tang2026cross}
      & \msd{76.05}{0.08}                 & \msd{71.43}{0.13}
      & \msd{60.70}{0.34}                 & \msd{76.59}{0.50}
      & \msd{68.38}{0.19}                 & \msd{74.01}{0.19}
      & \msd{\textbf{0.44}}{0.02}         & \msd{99.79}{0.01}
      & \msd{15.09}{1.44}                 & \msd{97.10}{0.53}
      & \msd{34.07}{0.47}                 & \msd{92.63}{0.27}
      & \msd{\underline{16.53}}{0.50}     & \msd{\underline{96.50}}{0.15}
      \\
    \rowgap
    TANL \cite{zhang2026activation}
      & \msd{\underline{62.47}}{0.18}     & \msd{\underline{83.94}}{0.13}
      & \msd{\textbf{56.81}}{0.60}        & \msd{\underline{85.27}}{0.14}
      & \msd{\underline{59.64}}{0.29}     & \msd{\underline{84.60}}{0.08}
      & \msd{\underline{0.45}}{0.00}      & \msd{\textbf{99.84}}{0.01}
      & \msd{\underline{11.63}}{0.65}     & \msd{\underline{97.23}}{0.09}
      & \msd{39.07}{0.39}                 & \msd{91.68}{0.08}
      & \msd{17.05}{0.14}                 & \msd{96.25}{0.01}
      \\
    \rowgap
    CAMP (Proposed)
      & \msd{\textbf{25.21}}{0.21}        & \msd{\textbf{93.21}}{0.06}
      & \msd{66.90}{0.57}                 & \msd{\textbf{86.89}}{0.34}
      & \msd{\textbf{46.05}}{0.39}        & \msd{\textbf{90.05}}{0.19}
      & \msd{0.83}{0.04}                  & \msd{99.75}{0.01}
      & \msd{\textbf{8.29}}{0.62}         & \msd{\textbf{98.24}}{0.05}
      & \msd{\textbf{28.46}}{0.87}        & \msd{\textbf{94.17}}{0.13}
      & \msd{\textbf{12.52}}{0.40}        & \msd{\textbf{97.39}}{0.06}
      \\
    \bottomrule
  }
\end{wtable}

However, on NINCO, CAMP achieved the highest AUROC but an FPR@95 of 66.90\%, compared with 56.81\% for TANL and 68.78\% for MCM.
This result shows that improved overall ranking does not always reduce ID false rejection at high OOD recall.
NINCO samples accounted for only 11.6\% of the stream, compared with 52.1\% for SSB-hard (Table~\ref{tab:B1}).
Section~\ref{sec:5.3.5} shows that CAMP required a higher OOD ratio to outperform MCM in average FPR@95 on near-OOD than on far-OOD.
This pattern may help explain CAMP's limited FPR@95 improvement over MCM on NINCO.
On far-OOD, CAMP's average FPR@95 and AUROC were 12.52\% and 97.39\%, respectively.
CAMP achieved the best results in both metrics on Textures and OpenImage-O, showing that its gains also extended beyond the near-OOD setting.
Overall, these results support constructing an OOD detection score from stream and ID statistics estimated without confidence-based hard selection although the benefit varies across test streams.

\subsection{Further Analysis}\label{sec:5.3}

\subsubsection{Selection-Free Estimation Analysis}\label{sec:5.3.1}

\runinhead{Estimation of the ID statistics.} To examine how closely CAMP estimates the ID statistics without labels, we compared its estimates with the oracle, the mean and covariance of all ID samples of the stream.
The oracle direction is obtained by applying Equation~\eqref{eq:8} to these statistics using the same stream mean.
To measure the error that remains for estimation with a finite window of $N$ samples, we applied Equations~\eqref{eq:5} and \eqref{eq:6} only to the ID samples in the window.
We refer to the result as the window oracle.
The true classes replaced the pseudo-labels, and every sample was assigned the same confidence.
We also examined the ID memory of TANL, the strongest competing method, which retains samples classified as ID according to its threshold \cite{zhang2026activation}.
For this comparison, we computed the mean and covariance from the image features of these samples, assigning equal weight to each sample.
The error of the estimated ID mean is its Mahalanobis distance to the oracle ID mean, and the error of the ID covariance is its relative error after whitening with the oracle ID covariance.
As shown in Figure~\ref{fig:3}, CAMP followed the trend of the window oracle throughout the stream.
Its errors decreased as the window filled and then stabilized once the window reached its fixed capacity.
The error of its ID covariance remained close to that of the window oracle, and its direction $u$ reached a cosine similarity of 0.80 with the oracle direction, compared with 0.96 for the window oracle.
This result indicates that the confidence weights estimate the ID distribution without labels, with the remaining gap mainly in the ID mean.
In contrast, the statistics estimated from TANL's ID memory remained far from the oracle statistics throughout the stream.
The ImageNet-1K benchmark showed the same pattern.

\runinhead{Effect of selection-free estimation.} To investigate whether avoiding selection improves CAMP's detection performance, we restricted its window to the samples admitted by a hard selection rule.
We applied the selection rule of TANL to the same streams \cite{zhang2026activation}.
The rule admits a sample to its ID or OOD memory only when the score of the sample lies outside a margin around a threshold, and the window kept only the admitted samples.
We increased this margin from zero, which admits every sample, to 0.95. The default margin of TANL is 0.2. The window size and Equations~\eqref{eq:4} \textasciitilde{} \eqref{eq:10} were unchanged.
Hence, only the samples in the window differed.
Because such a window filled more slowly under hard selection, every sample in the stream was scored offline using the direction of the last window, which was full at every margin.
Consequently, these results differ from those in Table~\ref{tab:2}.
As shown in Figure~\ref{fig:4}, wider margins caused the rule to discard more samples and reduced detection performance.
With the default margin, the rule discarded a small proportion of the stream and had little effect on detection performance.
With a margin of 0.95, the rule discarded about two thirds of the stream and reduced the AUROC from 94.82\% to 65.65\%.
This result indicates that the discarded samples contain information useful for CAMP's detection.

\begin{cfigure}[tb]
  \centering
  \includegraphics[width=\linewidth]{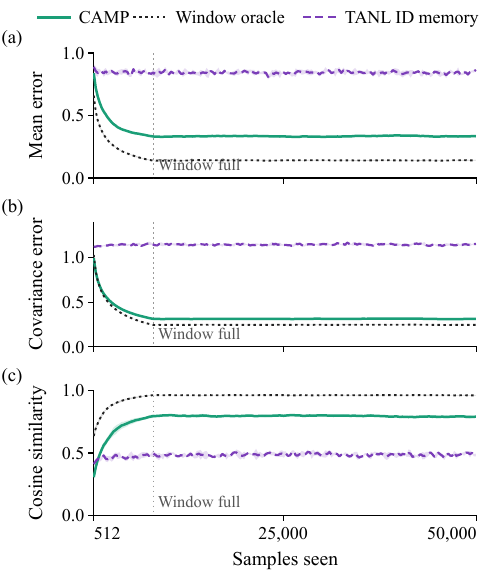}
  \caption{ID distribution estimation as the stream progresses on the OpenOOD ImageNet-1K benchmark.
    (a) Error of the ID mean.
    (b) Error of the ID covariance.
    (c) Cosine similarity between $u$ and the oracle direction. ``Window full'' marks the point at which the window first holds $N = 8{, }192$ samples.
    Each line is averaged over five OOD datasets and three random seeds.
    The standard deviation across seeds did not exceed 0.05. The reference labeled ``Window oracle'' uses only the true ID samples in the window and illustrates the estimation error that remains even when ID membership is known.}
  \label{fig:3}
\end{cfigure}

\subsubsection{Ablation Study}\label{sec:5.3.2}

\begin{wtable}[tb]
  \centering
  \caption{Ablation study of CAMP on the ImageNet-1K and OpenOOD ImageNet-1K benchmarks (\%), evaluating the contributions of class balancing, covariance adjustment, and confidence weighting.
    Each value is the mean over three random seeds, with the standard deviation in parentheses.
    OpenOOD results are reported separately for near-OOD and far-OOD datasets.
    Lower FPR@95 and higher AUROC indicate better performance.}
  \label{tab:3}
  \footnotesize\setlength{\tabcolsep}{3pt}
  \fittable{lcccccc}{
    \toprule
    \multirow{2}{*}{Variant}
      & \multicolumn{2}{c}{ImageNet-1K}
      & \multicolumn{2}{c}{OpenOOD near-OOD}
      & \multicolumn{2}{c}{OpenOOD far-OOD}
      \\
    \cmidrule(lr){2-3} \cmidrule(lr){4-5} \cmidrule(lr){6-7}
      & FPR@95$\downarrow$ & AUROC$\uparrow$
      & FPR@95$\downarrow$ & AUROC$\uparrow$
      & FPR@95$\downarrow$ & AUROC$\uparrow$
      \\
    \midrule
    CAMP (Proposed)
      & 5.30 (0.15)        & 98.67 (0.03)
      & 46.05 (0.39)       & 90.05 (0.19)
      & 12.52 (0.40)       & 97.39 (0.06)
      \\
    \rowgap
    w/o class balancing
      & 20.09 (0.05)       & 96.41 (0.03)
      & 78.67 (0.18)       & 70.12 (0.09)
      & 19.09 (0.18)       & 96.45 (0.01)
      \\
    \rowgap
    w/o covariance adjustment
      & 10.42 (0.14)       & 97.75 (0.03)
      & 72.35 (0.48)       & 77.95 (0.05)
      & 23.17 (0.17)       & 95.24 (0.03)
      \\
    \rowgap
    w/o confidence weighting
      & 9.55 (0.31)        & 97.71 (0.05)
      & 50.97 (0.04)       & 86.81 (0.15)
      & 25.90 (0.56)       & 94.47 (0.14)
      \\
    \bottomrule
  }
\end{wtable}

To evaluate the contribution of each component of CAMP, we conducted an ablation study by removing confidence weighting, class balancing, and covariance adjustment one at a time.
As shown in Table~\ref{tab:3}, removing any component degraded the detection performance on both ImageNet-1K benchmarks, indicating that each component contributes to CAMP's detection performance.

\begin{cfigure}[tb]
  \centering
  \includegraphics[width=\linewidth]{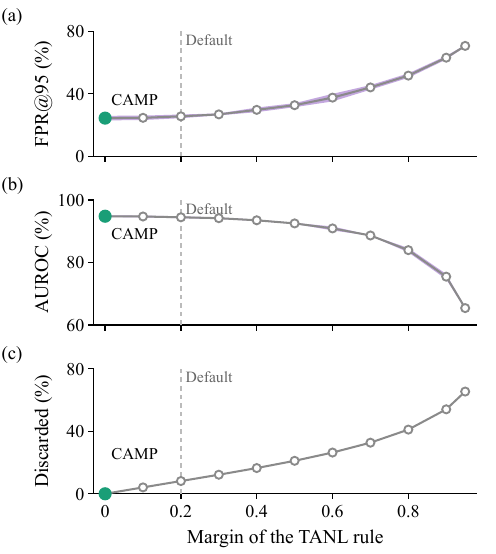}
  \caption{Detection performance when the window of CAMP retains only the samples admitted by the TANL selection rule on the OpenOOD ImageNet-1K benchmark.
    (a) FPR@95.
    (b) AUROC.
    (c) Share of the stream that the rule admitted to neither memory.
    The horizontal axis is the margin of the TANL rule.
    A margin of zero admits every sample, recovering the original CAMP configuration, and the dashed line marks TANL's default margin.
    Each point is averaged over five OOD datasets and three random seeds, with the shaded band indicating the standard deviation across the seeds.
    The standard deviation across seeds did not exceed 2.34, 0.84, and 0.16 percentage points in (a), (b), and (c), respectively.}
  \label{fig:4}
\end{cfigure}

Class balancing had the largest effect on ImageNet-1K and near-OOD.
It gives every predicted class the same total weight.
Without it, the FPR@95 on near-OOD increased from 46.05\% to 78.67\%.
The weights were proportional to the confidence over the whole window.
Hence, a predicted class containing many samples received a large total weight.
ID samples spread across the predicted classes, but many OOD samples were concentrated in a few of them.
These few classes therefore pulled the estimated ID mean toward the OOD samples.
Zero-shot confidence poorly separates near-OOD samples from ID samples, as the near-OOD results of MCM in Table~\ref{tab:2} show.
Hence, confidence weighting could not keep the weight of these near-OOD samples low, and the mean difference shrank most in the near-OOD setting.

The covariance adjustment attenuates the directions in which ID features vary widely, which would otherwise dominate the mean difference.
Replacing $\hat{\Sigma}_{\mathrm{ID}}$ in Equation~\eqref{eq:8} with the identity matrix removed this adjustment and increased the FPR@95 on near-OOD from 46.05\% to 72.35\%.
As shown in Figure~\ref{fig:5}, the adjustment widened the gap between the ID and OOD means, measured in units of the ID standard deviation, on both SSB-hard (near-OOD) and Textures (far-OOD).
The wider gap mattered most on near-OOD, where the OOD samples overlapped the ID samples before the adjustment.

Unlike the other two components, confidence weighting mattered most on far-OOD.
With equal weights assigned to all samples within each predicted class, the FPR@95 on far-OOD increased from 12.52\% to 25.90\%.
This result indicates that confidence is needed to lower the weight of OOD samples within each predicted class.
Without it, the OOD samples received a larger share of the weights.
The zero-shot confidence of MCM separates far-OOD samples from ID samples better than it separates near-OOD samples (Table~\ref{tab:2}), which explains why this weighting mattered most on far-OOD.
By combining the three components, the proposed CAMP obtains a direction that separates ID and OOD samples without selecting samples.

\subsubsection{Sensitivity Analysis}\label{sec:5.3.3}

To examine the stability of CAMP under different hyperparameter settings, we conducted a sensitivity analysis on the two ImageNet-1K benchmarks.
Rather than focusing only on the best configuration, this analysis evaluates how the hyperparameters affect both the detection performance and its stability across seeds.
As shown in Figure~\ref{fig:6}, we examined two hyperparameters: the window size $N$ and the ridge constant $\varepsilon$.

\begin{cfigure}[tb]
  \centering
  \includegraphics[width=\linewidth]{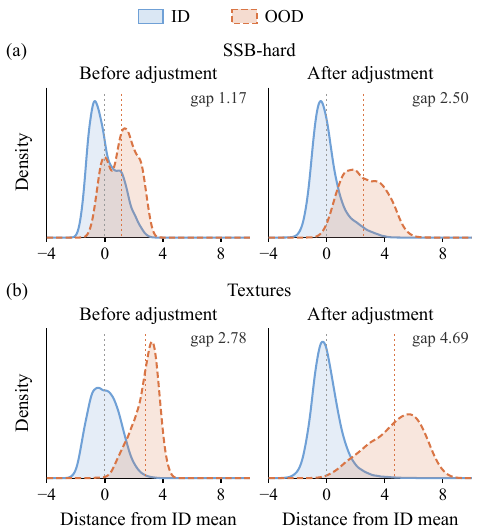}
  \caption{Distributions of ID and OOD samples projected onto the mean-difference direction before and after covariance adjustment on (a) SSB-hard (near-OOD) and (b) Textures (far-OOD) from OpenOOD ImageNet-1K.
    The horizontal axis shows the signed distance from the projected ID mean in units of the projected ID standard deviation.
    Dotted lines mark the ID and OOD means.
    The gap is the distance between these means in units of the ID standard deviation; a larger gap indicates greater separation relative to ID variability.
    Covariance adjustment increases the gap from 1.17 to 2.50 on SSB-hard and from 2.78 to 4.69 on Textures.
    Each density is averaged over three random seeds.}
  \label{fig:5}
\end{cfigure}

\runinhead{Window size ($N$).} The window size limits the memory of CAMP, which must stay bounded on a test stream of any length.
Figure~\ref{fig:6}(a) shows that the detection performance improved as $N$ increased up to 8,192 and then stabilized.
This indicates that CAMP requires enough samples to estimate the ID mean and covariance of 512-dimensional features.
Beyond 8,192, a larger window provided only a marginal gain, although the memory grows in proportion to $N$.
Thus, we set $N = 8{, }192$, the smallest window in the saturated range, and used it for all benchmarks.

\runinhead{Ridge constant ($\varepsilon$).} Figure~\ref{fig:6}(b) shows that the performance was stable for $\varepsilon$ between ${10}^{-4}$ and ${10}^{-3}$ and degraded for larger values.
A larger $\varepsilon$ weakens the covariance adjustment.
At $\varepsilon = {10}^{-1}$, the performance on near-OOD approached that of the ablation without covariance adjustment in Section~\ref{sec:5.3.2}.
The default value was fixed before the experiments and was not tuned on the test data.
Within the stable range, ${10}^{-4}$ was slightly better on near-OOD, whereas the default $\varepsilon = {10}^{-3}$ was better on ImageNet-1K, on far-OOD, and on average.
Thus, we kept $\varepsilon = {10}^{-3}$ for all benchmarks.

\begin{cfigure}[tb]
  \centering
  \includegraphics[width=\linewidth]{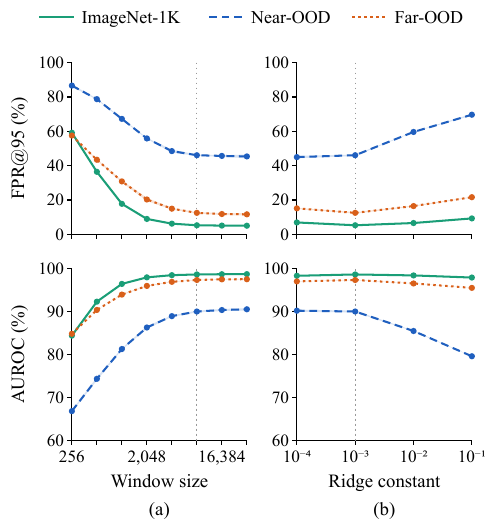}
  \caption{Sensitivity analysis of the hyperparameters of CAMP on the ImageNet-1K benchmark and OpenOOD ImageNet-1K: (a) window size $N$ and (b) ridge constant $\varepsilon$.
    The top and bottom rows show FPR@95 and AUROC.
    Vertical dotted lines mark the default values.
    Each point is the mean over three seeds, with the shaded band indicating the standard deviation across the seeds.
    The standard deviation across seeds did not exceed 1.29 and 0.34 percentage points in FPR@95 and AUROC, respectively.
    The tested window sizes $N$ were 256, 512, 1,024, 2,048, 4,096, 8,192, 16,384, and 32,768, and the tested ridge constants were ${10}^{-4}$, ${10}^{-3}$, ${10}^{-2}$, and ${10}^{-1}$.}
  \label{fig:6}
\end{cfigure}

Overall, the sensitivity analysis indicates that the proposed CAMP is stable over a reasonable range of hyperparameter settings, and its standard deviation across seeds remained small at every setting.

\subsubsection{Warm-up Length Analysis}\label{sec:5.3.4}

To examine how many test samples CAMP needs to estimate a reliable direction $u$, we estimated $u$ from the first $k$ samples of each test stream in the two ImageNet-1K benchmarks.
We then scored every sample in the corresponding stream by projecting its feature onto that direction (Equation~\eqref{eq:10}).
The number of samples was increased from two to the window size $N$.
The warm-up score of CAMP, the zero-shot confidence $\hat{p}(x)$ computed with the CLIP temperature (Sections~\ref{sec:4.4} and \ref{sec:5.1}), served as the baseline on the same streams because CAMP uses this score until the window holds $N_{\min}$ samples.
As shown in Figure~\ref{fig:7}, the direction carried no information with only a few dozen samples.
With so few samples, nearly every sample was the only one with its pseudo-label.
Hence, the estimated ID mean coincided with the stream mean (Equations~\eqref{eq:4} \textasciitilde{} \eqref{eq:6}), and the mean difference vanished.
The performance rose steeply as the window filled, crossed the warm-up score between 128 and 512 samples on every benchmark, and kept improving up to the full window.
This indicates that the direction needs a few hundred samples before it separates ID and OOD samples better than the zero-shot confidence, and that it continues to benefit from additional samples, consistent with the window-size result in Section~\ref{sec:5.3.3}.
A warm-up shorter than this crossing would score the first batches with a direction that performs worse than the warm-up score, whereas a longer one would keep using the warm-up score after the direction has become the better score.
The default $N_{\min} = 512$ lies beyond the crossing on every benchmark, with the smallest margin on near-OOD.
With batches of 256, CAMP scores only the first two batches of ImageNet-1K with the warm-up score.

\begin{cfigure}[tb]
  \centering
  \includegraphics[width=\linewidth]{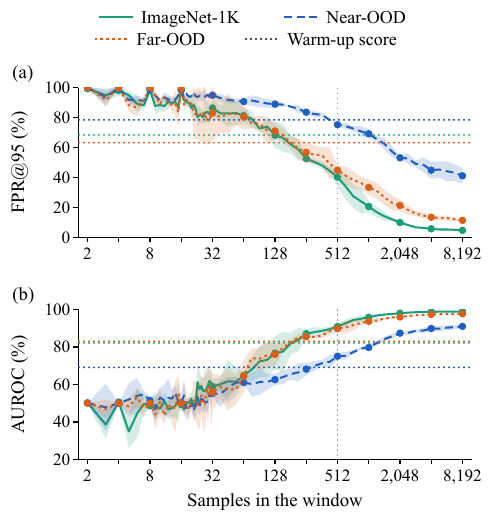}
  \caption{Detection performance using a projection direction $u$ estimated from the first samples of each stream on the ImageNet-1K benchmark and OpenOOD ImageNet-1K: (a) FPR@95 and (b) AUROC are evaluated over the entire stream and plotted against the number of samples used to estimate the direction.
    The horizontal dotted lines indicate the warm-up score of CAMP on the same streams, and the vertical dotted line marks the default $N_{\min} = 512$.
    Each point is the mean over three seeds, with the shaded band indicating the standard deviation across the seeds.
    The number of samples was increased by one up to 32, followed by four geometrically spaced steps per doubling up to 8,192. Markers are shown at powers of two.}
  \label{fig:7}
\end{cfigure}

\subsubsection{Robustness to the OOD Ratio}\label{sec:5.3.5}

To examine the robustness of CAMP to the OOD ratio, we varied the OOD ratio $\pi$ of every stream of the two ImageNet-1K benchmarks from 1\% to 99\% by randomly removing ID or OOD samples.
All hyperparameters were kept at their defaults.
MCM, which scores each sample without the stream, served as a reference on the same streams.
Figures~\ref{fig:8}(a) and (b) show that CAMP outperformed MCM on every benchmark for $\pi$ between 10\% and 90\% and fell below it only at the extremes.
This range includes the OOD ratio of the default streams of Section~\ref{sec:5.1}.
Figure~\ref{fig:8}(c) explains this result.
The norm of the mean difference grew with $\pi$ up to 80\%.
At 1\%, the norm was nearly the same on all benchmarks because the estimation error of a finite window dominated it.
This violates the first condition of Section~\ref{sec:4.5}.
Near-OOD required a higher ratio than far-OOD because the norm of its mean difference was about half as large.
Above 80\%, most samples of the window were OOD and received a large share of the confidence weights.
The estimated ID mean then moved toward the stream mean, and the norm of the mean difference decreased, which violates the second condition.

\begin{cfigure}[tb]
  \centering
  \includegraphics[width=\linewidth]{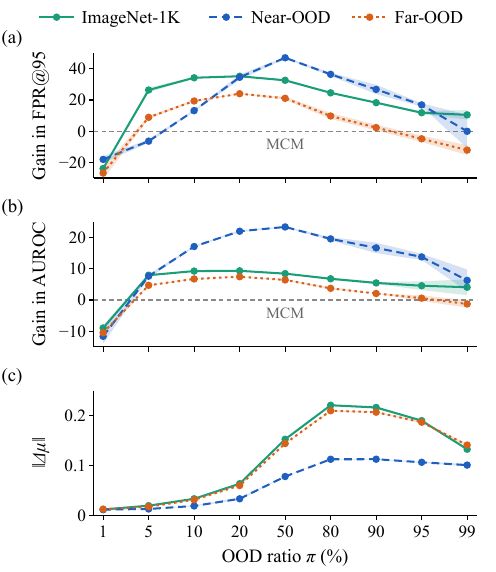}
  \caption{Performance of CAMP as a function of the OOD ratio $\pi$ on the ImageNet-1K benchmark and OpenOOD ImageNet-1K: (a) gain in FPR@95 over MCM, (b) gain in AUROC over MCM, and (c) norm of the mean difference $\|\Delta \mu \|$ at the end of the streams.
    Gains are measured in percentage points as the decrease in FPR@95 or the increase in AUROC relative to MCM on the same streams.
    Positive values indicate that CAMP outperforms MCM, and horizontal dashed lines mark zero gain.
    Each point is the mean over three random seeds, with shaded bands indicating the standard deviation across seeds.
    In (c), the standard deviation across seeds did not exceed 0.003.}
  \label{fig:8}
\end{cfigure}

\subsection{Complementarity with Existing Scores}\label{sec:5.4}

CAMP can be a model-agnostic method whose score can be combined with those of existing OOD detectors.
To examine whether CAMP complements existing OOD detection methods, we combined its score with each baseline score.
The baseline score was standardized with its mean and standard deviation over the window and added to $S(x)$ with equal weight without any tuning.
Until the window held $N_{\min}$ samples, the standardized baseline score was used alone.
As shown in Table~\ref{tab:4}, adding CAMP improved every compared method on every benchmark in both FPR@95 and AUROC.
The combination with TANL achieved the best FPR@95 and AUROC on ImageNet-1K and OpenOOD near-OOD.
In particular, on OpenOOD near-OOD, the combination reduced FPR@95 to 41.05\%, compared with 46.05\% for CAMP and 59.64\% for TANL alone.
These gains suggest that CAMP provides information not fully captured by the existing scores.
Existing methods rely on confidence-based scores for detection or sample selection during adaptation.
In contrast, CAMP constructs its projection score from stream and ID statistics estimated using all samples in a recent window without confidence-based hard selection.
However, the combinations did not always outperform CAMP alone.
On ImageNet-1K, where CAMP alone was already strong, only the combinations with TANL and CoEvo reduced its FPR@95. Because the two scores had equal weights, a weaker score could introduce errors into the combination.
Overall, these results support the use of CAMP as a complementary score for improving existing OOD detectors without additional training or tuning.

\begin{wtable}[tb]
  \centering
  \caption{Results of the compared methods alone and combined with CAMP on the ImageNet-1K benchmark and OpenOOD ImageNet-1K (\%). ``+ CAMP'' adds the standardized score of CAMP to that of the method above it with equal weight.
    Each value is the mean over three seeds, with the standard deviation in parentheses.
    The seeds vary only the sample order within each test stream, so zero-shot methods evaluated alone have zero standard deviation.
    OpenOOD results are reported separately for near-OOD and far-OOD datasets.
    Bold and underlined values indicate the best and second-best results in each column, respectively.
    Lower FPR@95 and higher AUROC indicate better performance.}
  \label{tab:4}
  \footnotesize\setlength{\tabcolsep}{3pt}
  \fittable{lcccccc}{
    \toprule
    \multirow{2}{*}{Method}
      & \multicolumn{2}{c}{ImageNet-1K}
      & \multicolumn{2}{c}{OpenOOD near-OOD}
      & \multicolumn{2}{c}{OpenOOD far-OOD}
      \\
    \cmidrule(lr){2-3} \cmidrule(lr){4-5} \cmidrule(lr){6-7}
      & FPR@95$\downarrow$       & AUROC$\uparrow$
      & FPR@95$\downarrow$       & AUROC$\uparrow$
      & FPR@95$\downarrow$       & AUROC$\uparrow$
      \\
    \midrule
    CAMP (Proposed)
      & 5.30 (0.15)              & 98.67 (0.03)
      & 46.05 (0.39)             & 90.05 (0.19)
      & 12.52 (0.40)             & 97.39 (0.06)
      \\
    \midrule
    \multicolumn{7}{c}{\textit{Zero-shot methods}} \\
    MCM \cite{ming2022delving}
      & 40.02 (0.00)             & 89.40 (0.00)
      & 77.09 (0.00)             & 69.05 (0.00)
      & 36.55 (0.00)             & 90.05 (0.00)
      \\
    \quad{}+ CAMP
      & 9.80 (0.11)              & 97.78 (0.01)
      & 46.18 (0.42)             & 89.02 (0.09)
      & 11.71 (0.35)             & 97.38 (0.04)
      \\
    \rowgap
    NegLabel \cite{jiang2024negative}
      & 24.92 (0.00)             & 94.55 (0.00)
      & 67.99 (0.00)             & 75.33 (0.00)
      & 23.50 (0.00)             & 94.92 (0.00)
      \\
    \quad{}+ CAMP
      & 6.42 (0.15)              & 98.57 (0.03)
      & 43.06 (0.20)             & \underline{90.76} (0.10)
      & 10.25 (0.18)             & \textbf{97.91} (0.02)
      \\
    \rowgap
    CSP \cite{chen2024conjugated}
      & 22.09 (0.00)             & 95.76 (0.00)
      & 69.87 (0.00)             & 75.01 (0.00)
      & 18.81 (0.00)             & 96.16 (0.00)
      \\
    \quad{}+ CAMP
      & 6.36 (0.14)              & 98.57 (0.03)
      & 43.86 (0.68)             & 90.46 (0.10)
      & \underline{9.85} (0.10)  & \textbf{97.91} (0.03)
      \\
    \midrule
    \multicolumn{7}{c}{\textit{Test-time methods}} \\
    AdaNeg \cite{zhang2024adaneg}
      & 18.76 (0.45)             & 96.45 (0.04)
      & 68.19 (0.02)             & 76.50 (0.19)
      & 17.27 (0.38)             & 96.46 (0.06)
      \\
    \quad{}+ CAMP
      & 7.88 (0.28)              & 98.57 (0.02)
      & 44.76 (0.70)             & 89.06 (0.17)
      & 10.95 (0.19)             & 97.82 (0.03)
      \\
    \rowgap
    OODD \cite{yang2025oodd}
      & 17.39 (0.18)             & 96.23 (0.01)
      & 77.17 (0.26)             & 75.81 (0.07)
      & 29.25 (0.09)             & 94.85 (0.02)
      \\
    \quad{}+ CAMP
      & 6.17 (0.10)              & 98.70 (0.03)
      & 46.26 (0.46)             & 90.05 (0.10)
      & 12.91 (0.25)             & 97.45 (0.03)
      \\
    \rowgap
    CoEvo \cite{tang2026cross}
      & 12.17 (0.76)             & 97.63 (0.20)
      & 68.38 (0.19)             & 74.01 (0.19)
      & 16.53 (0.50)             & 96.50 (0.15)
      \\
    \quad{}+ CAMP
      & \underline{4.74} (0.14)  & \underline{98.85} (0.03)
      & \underline{42.32} (0.45) & 90.54 (0.12)
      & \textbf{9.48} (0.33)     & \underline{97.87} (0.04)
      \\
    \rowgap
    TANL \cite{zhang2026activation}
      & 9.98 (0.13)              & 97.79 (0.02)
      & 59.64 (0.29)             & 84.60 (0.08)
      & 17.05 (0.14)             & 96.25 (0.01)
      \\
    \quad{}+ CAMP
      & \textbf{4.28} (0.05)     & \textbf{99.00} (0.02)
      & \textbf{41.05} (0.40)    & \textbf{91.37} (0.11)
      & 10.17 (0.10)             & 97.82 (0.02)
      \\
    \bottomrule
  }
\end{wtable}

\subsection{Results on CIFAR-10 and CIFAR-100}\label{sec:5.5}

\begin{wtable}[tb]
  \centering
  \caption{Results of CAMP and comparison methods on the CIFAR-10 and CIFAR-100 benchmarks of OpenOOD (\%), reported separately for near-OOD and far-OOD datasets.
    All methods use CLIP ViT-B/16 and the same test streams.
    Each value is the mean over three random seeds, with the standard deviation in parentheses.
    The seeds vary only the sample order within each stream.
    Zero-shot methods are unaffected by sample order, while AdaNeg also shows zero standard deviation at the reported precision.
    Bold and underlined values indicate the best and second-best results in each column, respectively.
    Lower FPR@95 and higher AUROC indicate better performance.}
  \label{tab:5}
  \footnotesize\setlength{\tabcolsep}{3pt}
  \fittable{lcccccccc}{
    \toprule
    \multirow{3}{*}{Method}
      & \multicolumn{4}{c}{CIFAR-10}
      & \multicolumn{4}{c}{CIFAR-100}
      \\
    \cmidrule(lr){2-5} \cmidrule(lr){6-9}
      & \multicolumn{2}{c}{Near-OOD}
      & \multicolumn{2}{c}{Far-OOD}
      & \multicolumn{2}{c}{Near-OOD}
      & \multicolumn{2}{c}{Far-OOD}
      \\
    \cmidrule(lr){2-3} \cmidrule(lr){4-5} \cmidrule(lr){6-7} \cmidrule(lr){8-9}
      & FPR@95$\downarrow$       & AUROC$\uparrow$
      & FPR@95$\downarrow$       & AUROC$\uparrow$
      & FPR@95$\downarrow$       & AUROC$\uparrow$
      & FPR@95$\downarrow$       & AUROC$\uparrow$
      \\
    \midrule
    \multicolumn{9}{c}{\textit{Zero-shot methods}} \\
    MCM \cite{ming2022delving}
      & 32.49 (0.00)             & 91.50 (0.00)
      & 19.07 (0.00)             & 95.60 (0.00)
      & 77.42 (0.00)             & 68.65 (0.00)
      & 53.62 (0.00)             & 77.74 (0.00)
      \\
    \rowgap
    NegLabel \cite{jiang2024negative}
      & 30.42 (0.00)             & 93.78 (0.00)
      & 18.36 (0.00)             & 95.80 (0.00)
      & 77.52 (0.00)             & 71.91 (0.00)
      & 62.53 (0.00)             & 77.98 (0.00)
      \\
    \rowgap
    CSP \cite{chen2024conjugated}
      & \textbf{28.34} (0.00)    & 94.00 (0.00)
      & 13.83 (0.00)             & 95.87 (0.00)
      & 74.37 (0.00)             & 72.20 (0.00)
      & 53.41 (0.00)             & 79.27 (0.00)
      \\
    \midrule
    \multicolumn{9}{c}{\textit{Test-time methods}} \\
    AdaNeg \cite{zhang2024adaneg}
      & \underline{28.66} (0.00) & \textbf{94.56} (0.00)
      & 6.86 (0.00)              & 98.35 (0.00)
      & 71.42 (0.00)             & \underline{77.57} (0.00)
      & 41.26 (0.00)             & 89.49 (0.00)
      \\
    \rowgap
    OODD \cite{yang2025oodd}
      & 33.96 (0.23)             & 91.16 (0.02)
      & 19.81 (0.36)             & 94.98 (0.21)
      & 82.31 (0.23)             & 69.21 (0.03)
      & 63.59 (0.10)             & 75.46 (0.02)
      \\
    \rowgap
    CoEvo \cite{tang2026cross}
      & 29.46 (0.20)             & \underline{94.30} (0.01)
      & \underline{6.72} (0.09)  & \underline{98.39} (0.02)
      & \underline{71.23} (0.31) & 77.31 (0.04)
      & 41.16 (0.94)             & 90.52 (0.18)
      \\
    \rowgap
    TANL \cite{zhang2026activation}
      & 36.59 (0.30)             & 91.79 (0.02)
      & 9.32 (0.28)              & 98.16 (0.05)
      & 74.76 (0.37)             & 73.40 (0.14)
      & \underline{34.78} (0.16) & \underline{92.34} (0.16)
      \\
    \rowgap
    CAMP (Proposed)
      & 29.65 (0.20)             & 93.62 (0.03)
      & \textbf{3.52} (0.16)     & \textbf{99.29} (0.03)
      & \textbf{55.26} (1.89)    & \textbf{88.13} (0.31)
      & \textbf{27.63} (0.70)    & \textbf{95.00} (0.17)
      \\
    \bottomrule
  }
\end{wtable}

\begin{wtable}[tb]
  \centering
  \caption{FPR@95 (\%) of CAMP and comparison methods with CLIP ResNet-50, ViT-B/32, and ViT-L/14 backbones on the ImageNet-1K benchmark (IN-1K) and the near-OOD and far-OOD groups of OpenOOD ImageNet-1K (Near and Far).
    Results with ViT-B/16 are reported in Tables~\ref{tab:1} and \ref{tab:2}.
    Each value is the mean over three random seeds, with the standard deviation in parentheses.
    The seeds vary only the sample order within each test stream, so zero-shot methods, which are unaffected by sample order, have zero standard deviation.
    Bold and underlined values indicate the best and second-best results in each column, respectively.
    Lower values indicate better performance.}
  \label{tab:6}
  \footnotesize\setlength{\tabcolsep}{3pt}
  \fittable{lccccccccc}{
    \toprule
    \multirow{2}{*}{Method}
      & \multicolumn{3}{c}{ResNet-50}
      & \multicolumn{3}{c}{ViT-B/32}
      & \multicolumn{3}{c}{ViT-L/14}
      \\
    \cmidrule(lr){2-4} \cmidrule(lr){5-7} \cmidrule(lr){8-10}
      & IN-1K                         & Near                          & Far
      & IN-1K                         & Near                          & Far
      & IN-1K                         & Near                          & Far
      \\
    \midrule
    \multicolumn{10}{c}{\textit{Zero-shot methods}} \\
    MCM \cite{ming2022delving}
      & \msd{44.21}{0.00}             & \msd{80.00}{0.00}             & \msd{40.46}{0.00}
      & \msd{42.75}{0.00}             & \msd{78.93}{0.00}             & \msd{37.84}{0.00}
      & \msd{36.90}{0.00}             & \msd{75.17}{0.00}             & \msd{34.65}{0.00}
      \\
    \rowgap
    NegLabel \cite{jiang2024negative}
      & \msd{28.79}{0.00}             & \msd{71.39}{0.00}             & \msd{27.64}{0.00}
      & \msd{27.96}{0.00}             & \msd{71.94}{0.00}             & \msd{25.76}{0.00}
      & \msd{25.28}{0.00}             & \msd{65.13}{0.00}             & \msd{23.76}{0.00}
      \\
    \rowgap
    CSP \cite{chen2024conjugated}
      & \msd{26.52}{0.00}             & \msd{72.70}{0.00}             & \msd{23.66}{0.00}
      & \msd{22.30}{0.00}             & \msd{73.00}{0.00}             & \msd{19.75}{0.00}
      & \msd{23.30}{0.00}             & \msd{62.26}{0.00}             & \msd{18.68}{0.00}
      \\
    \midrule
    \multicolumn{10}{c}{\textit{Test-time methods}} \\
    AdaNeg \cite{zhang2024adaneg}
      & \msd{20.98}{0.18}             & \msd{71.59}{0.03}             & \msd{21.86}{0.23}
      & \msd{21.21}{0.39}             & \msd{71.67}{0.01}             & \msd{20.10}{0.18}
      & \msd{20.23}{0.17}             & \msd{64.12}{0.02}             & \msd{18.56}{0.50}
      \\
    \rowgap
    OODD \cite{yang2025oodd}
      & \msd{19.30}{0.30}             & \msd{76.53}{0.27}             & \msd{30.09}{0.13}
      & \msd{16.70}{0.19}             & \msd{71.38}{0.85}             & \msd{26.33}{0.18}
      & \msd{17.68}{0.32}             & \msd{76.72}{0.26}             & \msd{30.65}{0.30}
      \\
    \rowgap
    CoEvo \cite{tang2026cross}
      & \msd{13.76}{0.69}             & \msd{71.81}{0.11}             & \msd{20.14}{1.17}
      & \msd{12.02}{0.33}             & \msd{72.12}{0.05}             & \msd{\underline{17.68}}{0.20}
      & \msd{\underline{13.30}}{1.99} & \msd{65.10}{0.30}             & \msd{\underline{14.38}}{1.07}
      \\
    \rowgap
    TANL \cite{zhang2026activation}
      & \msd{\underline{10.49}}{0.12} & \msd{\underline{65.54}}{1.16} & \msd{\underline{20.08}}{0.10}
      & \msd{\underline{11.95}}{0.32} & \msd{\underline{62.95}}{0.36} & \msd{19.94}{0.10}
      & \msd{14.76}{0.30}             & \msd{\underline{55.20}}{0.42} & \msd{16.87}{0.18}
      \\
    \rowgap
    CAMP (Proposed)
      & \msd{\textbf{4.55}}{0.09}     & \msd{\textbf{46.57}}{0.48}    & \msd{\textbf{10.69}}{0.21}
      & \msd{\textbf{5.96}}{0.13}     & \msd{\textbf{48.23}}{0.69}    & \msd{\textbf{15.29}}{0.35}
      & \msd{\textbf{4.42}}{0.13}     & \msd{\textbf{36.11}}{1.10}    & \msd{\textbf{9.58}}{0.22}
      \\
    \bottomrule
  }
\end{wtable}

\begin{wfigure}[tb]
  \centering
  \includegraphics[width=\linewidth]{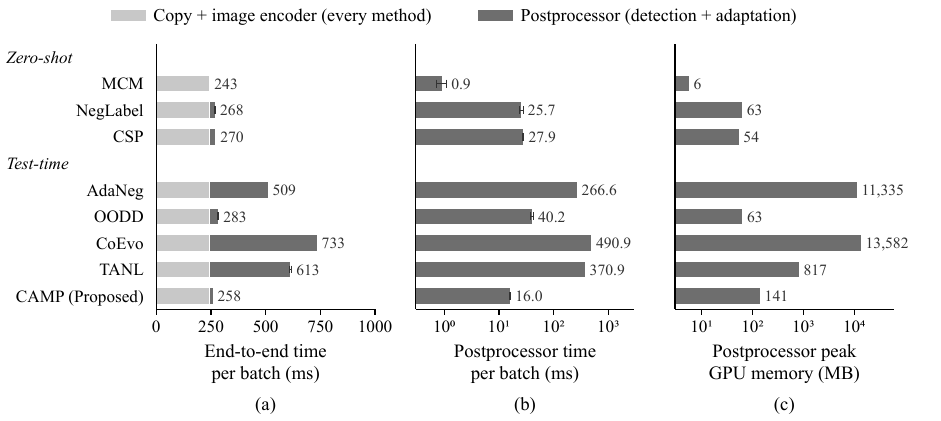}
  \caption{Computational cost on the ImageNet-1K benchmark.
    (a) Inference time including image transfer and encoding.
    (b) Detection and adaptation time.
    (c) Peak postprocessor GPU memory excluding the CLIP model.
    Timing results are based on median batch times from three runs, each over the 791 full batches scored after CAMP's window was filled.
    Bars in (a) and (b) show mean times, and error bars indicate standard deviations.
    The maximum standard deviations were 5.34 ms and 5.28 ms in (a) and (b), respectively.
    Memory usage is the maximum measured across streams and runs.
    Image loading, preprocessing, and initial setup are excluded from timing.
    Panels (b) and (c) use logarithmic scales.}
  \label{fig:9}
\end{wfigure}

To examine whether CAMP generalizes to smaller ID label spaces, we evaluated it on the CIFAR-10 and CIFAR-100 benchmarks of OpenOOD with the same hyperparameters as for ImageNet-1K.
For each benchmark, the near-OOD datasets are the other CIFAR dataset and TinyImageNet \cite{le2015tiny}, and the far-OOD datasets are MNIST \cite{lecun1998gradient}, SVHN \cite{netzer2011reading}, Textures, and Places365 \cite{zhou2018places}. As shown in Table~\ref{tab:5}, CAMP achieved the best average results on CIFAR-100 in both groups and on CIFAR-10 far-OOD.
The gain was largest on CIFAR-100, where CAMP reduced the near-OOD FPR@95 of the best compared method from 71.23\% to 55.26\%.
These results support the generalization of CAMP to smaller ID label spaces without benchmark-specific hyperparameter tuning.
However, on CIFAR-10 near-OOD, CAMP was within 1.31 percentage points of the best FPR@95 but did not achieve the best result.
The shortfall came from the stream containing CIFAR-100 (Table~\ref{tab:B2}), on which CAMP ranked last of the eight methods.
The images of CIFAR-100 come from the same source as CIFAR-10 and differ only in their classes.
This stream had the shortest mean difference among all CIFAR-10 streams, although about half of its samples were OOD (Table~\ref{tab:B1}).
CAMP estimated the direction of this mean difference accurately, but the CIFAR-100 samples lay close to the ID samples along that direction.
Appendix~\ref{sec:B.2} examines the dataset-level gains and exceptions in detail.

\subsection{Results with Other CLIP Backbones}\label{sec:5.6}

To examine whether CAMP depends on a particular image encoder, we repeated the experiments on the two ImageNet-1K benchmarks with three additional CLIP backbones: ResNet-50, ViT-B/32, and ViT-L/14. CAMP used the same hyperparameter settings determined in Sections~\ref{sec:5.3.3} and \ref{sec:5.3.4} for all three backbone models without any backbone-specific tuning.
The compared methods were rerun with each backbone on the same streams.
As shown in Table~\ref{tab:6}, CAMP achieved the lowest FPR@95 with every backbone on ImageNet-1K, near-OOD, and far-OOD.
The improvement was largest on near-OOD, where CAMP reduced the FPR@95 of the best compared method with every backbone.
These results support CAMP's applicability across different image encoders.

\subsection{Computational Cost}\label{sec:5.7}

To examine the computational cost of using the full recent window, we compared CAMP with existing methods on the ImageNet-1K benchmark.
We evaluated their released postprocessing code in a common framework using CLIP ViT-B/16, batches of 256 images, and a single NVIDIA RTX 3090 GPU.
For each measured component, we reported the mean and standard deviation of the median batch times across three runs.
CAMP had the shortest detection and adaptation time among the compared test-time methods, and its inference time remained within the range of the zero-shot methods.
As shown in Figure~\ref{fig:9}(a), CAMP required 258.3 ms per batch, compared with 243.2--270.2 ms for the zero-shot methods, 282.5 ms for OODD, and 508.9--733.2 ms for AdaNeg, CoEvo, and TANL.
Its detection and adaptation took 16.0 ms per batch, compared with 40.2 ms for OODD and 266.6--490.9 ms for the other test-time methods (Figure~\ref{fig:9}(b)).
CAMP computes one projection direction from the window statistics and applies it to all samples in a batch.
Several compared methods repeatedly compute scores using text features from large label pools or visual features stored in memory, with additional operations such as proxy construction or label selection.
These differences in computation may help explain CAMP's shorter postprocessor time.
Although CAMP used more GPU memory than the zero-shot methods and OODD, its peak postprocessor memory of 141 MB was substantially lower than that of AdaNeg, CoEvo, and TANL (Figure~\ref{fig:9}(c)).
Together with the detection results in Table~\ref{tab:1}, these measurements indicate that CAMP achieved improved detection performance with inference times comparable to those of the zero-shot methods and relatively efficient memory use among the test-time methods.
\section{Conclusion}\label{sec:6}

In this study, we proposed CAMP, a selection-free test-time OOD detection method for VLMs.
Existing test-time methods adapt only with the samples that they classify confidently.
Hence, their memories overrepresent the easy regions of the test stream.
CAMP instead keeps all recent samples in a window, computes the mean difference between the stream mean and the estimated ID mean, and scores each sample by its projection onto this covariance-adjusted direction.
On the two ImageNet-1K benchmarks, CAMP achieved the best average performance, with the largest gain on near-OOD.
The analysis of selection-free estimation showed that CAMP estimates the ID distribution without labels and that selecting the window samples by confidence reduces detection performance.
CAMP also generalized to CIFAR-10, CIFAR-100, and other CLIP backbones.

Despite these results, the performance of CAMP depends on the OOD ratio of the stream.
When OOD samples are rare, the estimation error of the window dominates the mean difference.
When they constitute most of the window, they receive a large share of the confidence weights and pull the estimated ID mean toward the stream mean.
In both cases, CAMP can perform worse than the zero-shot score.
Future work should combine CAMP with a sample-level score, using a weight determined by the norm of the mean difference relative to its estimation error, and estimate the OOD ratio of the stream to correct the confidence weights.
Overall, CAMP shows that the whole test stream, rather than a confidently selected subset, provides a useful signal for test-time OOD detection with VLMs.

\section*{Declarations}
\bmhead{Funding}
This research was supported by Brain Korea 21 FOUR, the Ministry of Science and ICT (MSIT) in Korea under the ITRC support program supervised by the Institute of Information \& Communications Technology Planning \& Evaluation (IITP-2026-RS-2020-II201749), and the National Research Foundation of Korea grant funded by the Korea government (RS-2022-00144190).
 \bmhead{Competing interests}
The authors have no competing interests to declare that are relevant to the content of this article.
\bmhead{Data availability}
No new datasets were generated in this study.
All experiments use two publicly available benchmarks: the ImageNet-1K benchmark of MOS \cite{huang2021mos}, whose OOD test sets are drawn from iNaturalist, SUN, Places, and Textures, and the ImageNet-1K, CIFAR-10, and CIFAR-100 benchmarks of OpenOOD \cite{zhang2024openood}.
The data are available from the repositories of these benchmarks at \url{https://github.com/deeplearning-wisc/large_scale_ood} and \url{https://github.com/Jingkang50/OpenOOD}.
\bmhead{Code availability}
The code of CAMP is available at \url{https://github.com/hwoop/CAMP}.
\bmhead{Author contributions}
Conceptualization: Hyunwoo Park; Methodology: Hyunwoo Park, Saerin Lim, Seoung Bum Kim; Formal analysis: Hyunwoo Park, Saerin Lim; Investigation: Hyunwoo Park, Saerin Lim, Seoung Bum Kim; Validation: Hyunwoo Park; Visualization: Hyunwoo Park; Writing -- original draft preparation: Hyunwoo Park; Writing -- review and editing: Saerin Lim, Seoung Bum Kim; Funding acquisition: Seoung Bum Kim; Supervision: Seoung Bum Kim.

\bibliography{references}

\appendixstart

\section{Details of the Density-Ratio Interpretation}\label{app:A}
\setcounter{equation}{0}\setcounter{table}{0}

\subsection{Optimal Ranking for Frozen Features}\label{sec:A.1}

Section~\ref{sec:4.5} states that ranking by the density ratio $p_{\mathrm{stream}}(v)/p_{\mathrm{ID}}(v)$ is optimal for any $\pi > 0$.
This section explains why this ranking gives the best FPR@95 and AUROC even when $\pi$ is unknown.
CAMP uses the frozen CLIP features.
The densities $p_{\mathrm{ID}}$ and $p_{\mathrm{OOD}}$ may overlap in this feature space.
No score computed from the feature can perfectly separate ID and OOD samples in the overlapping region.
The best achievable ranking follows from the Neyman--Pearson lemma.
Among all detectors that reject the same fraction of ID samples, thresholding the likelihood ratio $p_{\mathrm{OOD}}(v)/p_{\mathrm{ID}}(v)$ rejects the largest fraction of OOD samples \cite{neyman1933problem}.
Ranking by the likelihood ratio is optimal at every threshold among all scores computed from the feature.
Thus, it attains the best FPR@95 and AUROC.
Only the order of the scores matters.
Any strictly increasing function of the likelihood ratio is equally optimal.
Dividing the stream density $p_{\mathrm{stream}} = (1-\pi)p_{\mathrm{ID}}+\pi p_{\mathrm{OOD}}$ by $p_{\mathrm{ID}}$ gives the following:
\begin{equation}
  \label{eq:A1}
  \frac{p_{\mathrm{stream}}(v)}{p_{\mathrm{ID}}(v)} = (1-\pi)+\pi \frac{p_{\mathrm{OOD}}(v)}{p_{\mathrm{ID}}(v)}.
\end{equation}

For $\pi > 0$, the density ratio is an increasing function of the likelihood ratio, and solving Equation~\eqref{eq:A1} for the likelihood ratio gives Equation~\eqref{eq:11}.
Ranking by the density ratio is optimal for any $\pi > 0$, and the value of $\pi$ is not needed.

\subsection{Proof of Proposition 1}\label{sec:A.2}

Section~\ref{sec:4.5} replaces Equation~\eqref{eq:12} with Equation~\eqref{eq:13} and gives the unique minimizer of Equation~\eqref{eq:13} in Proposition 1. This section shows why Equation~\eqref{eq:13} does not explicitly contain the density ratio and derives this minimizer.
Let $t(v) = p_{\mathrm{stream}}(v)/p_{\mathrm{ID}}(v)$ denote the density ratio.
For any function $g$ of the feature, the expectations in Equations~\eqref{eq:12} and \eqref{eq:13} are defined as follows:
\begin{equation}
  \label{eq:A2}
  \begin{aligned}
    \mathbb{E}_{\mathrm{ID}}[g(v)] &= \int p_{\mathrm{ID}}(v)g(v)dv, \\
    \mathbb{E}_{\mathrm{stream}}[g(v)] &= \int p_{\mathrm{stream}}(v)g(v)dv.
  \end{aligned}
\end{equation}

Expanding the square in Equation~\eqref{eq:12} gives four terms:
\begin{equation}
  \label{eq:A3}
  \begin{split}
    & \frac{1}{2}\mathbb{E}_{\mathrm{ID}}[(f(v)-t(v))^2]+\frac{\varepsilon}{2}\|\beta\|^2 \eqstep
    = \frac{1}{2}\mathbb{E}_{\mathrm{ID}}[f(v)^2]-\mathbb{E}_{\mathrm{ID}}[f(v)t(v)] \eqbreak
    +\frac{1}{2}\mathbb{E}_{\mathrm{ID}}[t(v)^2]+\frac{\varepsilon}{2}\|\beta\|^2.
  \end{split}
\end{equation}

When $p_{\mathrm{ID}} > 0$ wherever $p_{\mathrm{stream}} > 0$, the ID density cancels the denominator of $t$ in the second term:
\begin{equation}
  \label{eq:A4}
  \begin{split}
    & \mathbb{E}_{\mathrm{ID}}[f(v)t(v)] \eqstep
    = \int p_{\mathrm{ID}}(v)f(v)\frac{p_{\mathrm{stream}}(v)}{p_{\mathrm{ID}}(v)}dv \eqstep
    = \int p_{\mathrm{stream}}(v)f(v)dv = \mathbb{E}_{\mathrm{stream}}[f(v)].
  \end{split}
\end{equation}

The third term does not depend on $\alpha$ and $\beta$.
Equations~\eqref{eq:12} and \eqref{eq:13} differ only by this term and have the same minimizer when it is finite.
Equation~\eqref{eq:13} remains finite even when the term is infinite.
By Equation~\eqref{eq:A2}, the first two terms of Equation~\eqref{eq:13} can be written as the following integral:
\begin{equation}
  \label{eq:A5}
  \begin{split}
    & \frac{1}{2}\mathbb{E}_{\mathrm{ID}}[f(v)^2]-\mathbb{E}_{\mathrm{stream}}[f(v)] \eqstep
    = \int \left(\frac{1}{2}p_{\mathrm{ID}}(v)f(v)^2-p_{\mathrm{stream}}(v)f(v)\right)dv.
  \end{split}
\end{equation}

For each $v$ with $p_{\mathrm{ID}}(v) > 0$, the integrand is a parabola in $f(v)$ minimized at $f(v) = t(v)$.
Over all functions, the density ratio itself minimizes the first two terms of Equation~\eqref{eq:13}.

The linear function $f(v) = \alpha +\beta^{\top}(v-\mu_{\mathrm{ID}})$ is expressed in terms of features centered at the ID mean.
The definitions of $\mu_{\mathrm{ID}}$, $\Sigma_{\mathrm{ID}}$, and $\mu_{\mathrm{stream}}$ give:
\begin{equation}
  \label{eq:A6}
  \begin{aligned}
    \mathbb{E}_{\mathrm{ID}}[v-\mu_{\mathrm{ID}}] &= 0, \\
    \mathbb{E}_{\mathrm{ID}}[(v-\mu_{\mathrm{ID}})(v-\mu_{\mathrm{ID}})^{\top}] &= \Sigma_{\mathrm{ID}}, \\
    \mathbb{E}_{\mathrm{stream}}[v-\mu_{\mathrm{ID}}] &= \mu_{\mathrm{stream}}-\mu_{\mathrm{ID}}.
  \end{aligned}
\end{equation}

The two expectations in Equation~\eqref{eq:13} then become the following:
\begin{equation}
  \label{eq:A7}
  \begin{split}
    \mathbb{E}_{\mathrm{ID}}[f(v)^2] &= \alpha^2+2\alpha \beta^{\top}\mathbb{E}_{\mathrm{ID}}[v-\mu_{\mathrm{ID}}] \eqbreak
    +\beta^{\top}\mathbb{E}_{\mathrm{ID}}[(v-\mu_{\mathrm{ID}})(v-\mu_{\mathrm{ID}})^{\top}]\beta \eqstep
    = \alpha^2+\beta^{\top}\Sigma_{\mathrm{ID}}\beta,
  \end{split}
\end{equation}
\begin{equation}
  \label{eq:A8}
  \begin{split}
    \mathbb{E}_{\mathrm{stream}}[f(v)] &= \alpha +\beta^{\top}\mathbb{E}_{\mathrm{stream}}[v-\mu_{\mathrm{ID}}] \eqstep
    = \alpha +\beta^{\top}(\mu_{\mathrm{stream}}-\mu_{\mathrm{ID}}).
  \end{split}
\end{equation}

Equation~\eqref{eq:13} separates into two terms, one depending only on $\alpha$ and the other only on $\beta$:
\begin{equation}
  \label{eq:A9}
  \begin{split}
    J(\alpha, \beta) &= \left(\frac{1}{2}\alpha^2-\alpha\right) \eqbreak
    +\Bigl(\frac{1}{2}\beta^{\top}(\Sigma_{\mathrm{ID}}+\varepsilon I)\beta \eqbreak
    -\beta^{\top}(\mu_{\mathrm{stream}}-\mu_{\mathrm{ID}})\Bigr).
  \end{split}
\end{equation}

Setting the derivatives of Equation~\eqref{eq:A9} with respect to $\alpha$ and $\beta$ to zero gives the following:
\begin{equation}
  \label{eq:A10}
  \begin{aligned}
    \frac{\partial J}{\partial \alpha} &= \alpha -1 = 0, \\
    \frac{\partial J}{\partial \beta} &= (\Sigma_{\mathrm{ID}}+\varepsilon I)\beta -(\mu_{\mathrm{stream}}-\mu_{\mathrm{ID}}) = 0.
  \end{aligned}
\end{equation}

Solving these equations yields $\alpha = 1$ and $\beta = (\Sigma_{\mathrm{ID}}+\varepsilon I)^{-1}(\mu_{\mathrm{stream}}-\mu_{\mathrm{ID}})$.
The Hessian of $J$ is block diagonal with the blocks $1$ and $\Sigma_{\mathrm{ID}}+\varepsilon I$, both of which are positive definite.
Hence, the solution is unique.
\section{Details and Full Results of the Experiments}\label{app:B}
\setcounter{equation}{0}\setcounter{table}{0}

\subsection{Stream Composition}\label{sec:B.1}

Each OOD dataset is combined with the entire ID test set to form a test stream (Section~\ref{sec:5.1}).
This section provides the OOD ratio for each stream to supplement the discussion in Sections~\ref{sec:5.1}, \ref{sec:5.2}, and \ref{sec:5.5}.
Table~\ref{tab:B1} summarizes the composition of the test streams across the four benchmarks.
Within each benchmark, the number of ID samples is fixed, while the number of OOD samples varies across datasets, resulting in different OOD proportions.

\begin{wtable}[tb]
  \centering
  \caption{Composition of the test streams used to evaluate CAMP and comparison methods on the ImageNet-1K, OpenOOD ImageNet-1K, CIFAR-10, and CIFAR-100 benchmarks.
    Each stream combines the ID test set with one OOD dataset.
    The table reports the numbers of ID and OOD samples and the OOD ratio, defined as the percentage of OOD samples in the stream. ``Near'' and ``Far'' indicate near-OOD and far-OOD datasets, respectively; ``--'' indicates that this distinction is not used.}
  \label{tab:B1}
  \footnotesize\setlength{\tabcolsep}{3pt}
  \fittable{lllccc}{
    \toprule
    Benchmark & Group & OOD dataset & ID samples & OOD samples & OOD ratio (\%) \\
    \midrule
    ImageNet-1K & -- & iNaturalist & 50,000 & 10,000 & 16.7 \\
    & -- & SUN & 50,000 & 10,000 & 16.7 \\
    & -- & Places & 50,000 & 10,000 & 16.7 \\
    & -- & Textures & 50,000 & 5,640 & 10.1 \\
    \rowgap
    OpenOOD ImageNet-1K & Near & SSB-hard & 45,000 & 49,000 & 52.1 \\
    & Near & NINCO & 45,000 & 5,879 & 11.6 \\
    & Far & iNaturalist & 45,000 & 10,000 & 18.2 \\
    & Far & Textures & 45,000 & 5,160 & 10.3 \\
    & Far & OpenImage-O & 45,000 & 15,869 & 26.1 \\
    \rowgap
    CIFAR-10 & Near & CIFAR-100 & 9,000 & 9,000 & 50.0 \\
    & Near & TinyImageNet & 9,000 & 7,793 & 46.4 \\
    & Far & MNIST & 9,000 & 70,000 & 88.6 \\
    & Far & SVHN & 9,000 & 26,032 & 74.3 \\
    & Far & Textures & 9,000 & 5,640 & 38.5 \\
    & Far & Places365 & 9,000 & 35,195 & 79.6 \\
    \rowgap
    CIFAR-100 & Near & CIFAR-10 & 9,000 & 10,000 & 52.6 \\
    & Near & TinyImageNet & 9,000 & 6,526 & 42.0 \\
    & Far & MNIST & 9,000 & 70,000 & 88.6 \\
    & Far & SVHN & 9,000 & 26,032 & 74.3 \\
    & Far & Textures & 9,000 & 5,640 & 38.5 \\
    & Far & Places365 & 9,000 & 33,773 & 79.0 \\
    \bottomrule
  }
\end{wtable}

\subsection{Per-Dataset Results on CIFAR}\label{sec:B.2}

To examine whether the average improvements reported in Section~\ref{sec:5.5} hold across individual OOD datasets, we provide detailed results in Tables~\ref{tab:B2} and \ref{tab:B3}.
These tables supplement the group averages in Table~\ref{tab:5} and show where CAMP's performance is limited.
Across the two benchmarks, CAMP achieved the lowest FPR@95 on all but two OOD datasets.
On MNIST, CAMP and TANL both achieved FPR@95 values close to 0\% and AUROC values close to 100\% in both benchmarks.
In the CIFAR-10 benchmark, CAMP achieved the lowest FPR@95 on all far-OOD datasets and on TinyImageNet.
Its AUROC on these datasets was also the highest or close to the best result.
However, on CIFAR-100, CAMP had the highest FPR@95 and the lowest AUROC among the compared methods.
As discussed in Section~\ref{sec:5.5}, the projected ID and OOD means remained close even though the estimated projection direction was close to the oracle direction.
This limited separation may explain CAMP's poor detection performance on this stream.

In the CIFAR-100 benchmark, CAMP achieved the lowest FPR@95 on every OOD dataset except Textures.
On the remaining datasets, CAMP also achieved the highest AUROC or closely matched the best result.
The largest gains occurred on CIFAR-10, TinyImageNet, and Places365, where every competing method rejected more than 60\% of ID samples at 95\% OOD recall.
CAMP reduced these rates to 54.08\%, 56.44\%, and 44.26\%, respectively, and achieved the highest AUROC on all three datasets.
These gains, which occurred on both near-OOD and far-OOD datasets, showing that CAMP retained more ID samples at the same OOD recall and improved overall ID--OOD ranking.
However, on Textures, CAMP achieved an FPR@95 of 65.25\%, compared with 49.79\% for CSP, and also had a lower AUROC.
In contrast, CAMP achieved the best results in both metrics on Textures in the CIFAR-10 benchmark although the OOD ratio was 38.5\% in both streams (Table~\ref{tab:B1}).
This contrast shows that the OOD ratio alone does not explain CAMP's relative performance.
Its effectiveness also depends on the ID distribution against which the OOD samples are evaluated.
Overall, these results support CAMP's generalization to the CIFAR benchmarks without benchmark-specific tuning although its advantage did not extend to every ID--OOD pair.

\begin{wtable}[tb]
  \centering
  \caption{Per-dataset results of CAMP and comparison methods on the CIFAR-10 benchmark of OpenOOD, with CIFAR-100 and TinyImageNet as near-OOD datasets and MNIST, SVHN, Textures, and Places365 as far-OOD datasets (\%).
    Each value is the mean over three random seeds, with the standard deviation in parentheses. ``Average'' reports the mean across datasets within each OOD group.
    Bold and underlined values indicate the best and second-best results in each column, respectively.
    Lower FPR@95 and higher AUROC indicate better performance.}
  \label{tab:B2}
  \footnotesize\setlength{\tabcolsep}{3pt}
  \fittwo{lcccccc}{
    \toprule
    \multirow{3}{*}{Method}
      & \multicolumn{6}{c}{Near-OOD}
      \\
    \cmidrule(lr){2-7}
      & \multicolumn{2}{c}{CIFAR-100}
      & \multicolumn{2}{c}{TinyImageNet}
      & \multicolumn{2}{c}{Average}
      \\
    \cmidrule(lr){2-3} \cmidrule(lr){4-5} \cmidrule(lr){6-7}
      & FPR@95$\downarrow$            & AUROC$\uparrow$
      & FPR@95$\downarrow$            & AUROC$\uparrow$
      & FPR@95$\downarrow$            & AUROC$\uparrow$
      \\
    \midrule
    \multicolumn{7}{c}{\textit{Zero-shot methods}} \\
    MCM \cite{ming2022delving}
      & \msd{\textbf{29.19}}{0.00}    & \msd{\textbf{92.13}}{0.00}
      & \msd{35.79}{0.00}             & \msd{90.87}{0.00}
      & \msd{32.49}{0.00}             & \msd{91.50}{0.00}
      \\
    \rowgap
    NegLabel \cite{jiang2024negative}
      & \msd{41.92}{0.00}             & \msd{91.29}{0.00}
      & \msd{18.92}{0.00}             & \msd{96.27}{0.00}
      & \msd{30.42}{0.00}             & \msd{93.78}{0.00}
      \\
    \rowgap
    CSP \cite{chen2024conjugated}
      & \msd{\underline{37.89}}{0.00} & \msd{91.64}{0.00}
      & \msd{18.80}{0.00}             & \msd{96.36}{0.00}
      & \msd{\textbf{28.34}}{0.00}    & \msd{94.00}{0.00}
      \\
    \midrule
    \multicolumn{7}{c}{\textit{Test-time methods}} \\
    AdaNeg \cite{zhang2024adaneg}
      & \msd{42.68}{0.00}             & \msd{\underline{91.92}}{0.00}
      & \msd{\underline{14.63}}{0.00} & \msd{\underline{97.21}}{0.00}
      & \msd{\underline{28.66}}{0.00} & \msd{\textbf{94.56}}{0.00}
      \\
    \rowgap
    OODD \cite{yang2025oodd}
      & \msd{41.92}{0.25}             & \msd{90.24}{0.01}
      & \msd{26.00}{0.21}             & \msd{92.08}{0.05}
      & \msd{33.96}{0.23}             & \msd{91.16}{0.02}
      \\
    \rowgap
    CoEvo \cite{tang2026cross}
      & \msd{43.93}{0.38}             & \msd{91.43}{0.03}
      & \msd{15.00}{0.08}             & \msd{97.17}{0.02}
      & \msd{29.46}{0.20}             & \msd{\underline{94.30}}{0.01}
      \\
    \rowgap
    TANL \cite{zhang2026activation}
      & \msd{45.79}{0.26}             & \msd{90.29}{0.05}
      & \msd{27.38}{0.33}             & \msd{93.30}{0.08}
      & \msd{36.59}{0.30}             & \msd{91.79}{0.02}
      \\
    \rowgap
    CAMP (Proposed)
      & \msd{52.37}{0.46}             & \msd{88.61}{0.02}
      & \msd{\textbf{6.93}}{0.16}     & \msd{\textbf{98.63}}{0.05}
      & \msd{29.65}{0.20}             & \msd{93.62}{0.03}
      \\
    \midrule
  }{lcccccccccc}{
    \multirow{3}{*}{Method}
      & \multicolumn{10}{c}{Far-OOD}
      \\
    \cmidrule(lr){2-11}
      & \multicolumn{2}{c}{MNIST}
      & \multicolumn{2}{c}{SVHN}
      & \multicolumn{2}{c}{Textures}
      & \multicolumn{2}{c}{Places365}
      & \multicolumn{2}{c}{Average}
      \\
    \cmidrule(lr){2-3} \cmidrule(lr){4-5} \cmidrule(lr){6-7} \cmidrule(lr){8-9} \cmidrule(lr){10-11}
      & FPR@95$\downarrow$            & AUROC$\uparrow$
      & FPR@95$\downarrow$            & AUROC$\uparrow$
      & FPR@95$\downarrow$            & AUROC$\uparrow$
      & FPR@95$\downarrow$            & AUROC$\uparrow$
      & FPR@95$\downarrow$            & AUROC$\uparrow$
      \\
    \midrule
    \multicolumn{11}{c}{\textit{Zero-shot methods}} \\
    MCM \cite{ming2022delving}
      & \msd{2.60}{0.00}              & \msd{98.93}{0.00}
      & \msd{5.38}{0.00}              & \msd{98.30}{0.00}
      & \msd{14.92}{0.00}             & \msd{95.54}{0.00}
      & \msd{53.40}{0.00}             & \msd{89.63}{0.00}
      & \msd{19.07}{0.00}             & \msd{95.60}{0.00}
      \\
    \rowgap
    NegLabel \cite{jiang2024negative}
      & \msd{11.27}{0.00}             & \msd{95.19}{0.00}
      & \msd{14.23}{0.00}             & \msd{96.44}{0.00}
      & \msd{4.83}{0.00}              & \msd{98.86}{0.00}
      & \msd{43.11}{0.00}             & \msd{92.73}{0.00}
      & \msd{18.36}{0.00}             & \msd{95.80}{0.00}
      \\
    \rowgap
    CSP \cite{chen2024conjugated}
      & \msd{7.83}{0.00}              & \msd{95.67}{0.00}
      & \msd{12.36}{0.00}             & \msd{94.44}{0.00}
      & \msd{3.04}{0.00}              & \msd{99.22}{0.00}
      & \msd{32.10}{0.00}             & \msd{94.15}{0.00}
      & \msd{13.83}{0.00}             & \msd{95.87}{0.00}
      \\
    \midrule
    \multicolumn{11}{c}{\textit{Test-time methods}} \\
    AdaNeg \cite{zhang2024adaneg}
      & \msd{4.03}{0.00}              & \msd{98.40}{0.00}
      & \msd{3.47}{0.00}              & \msd{98.98}{0.00}
      & \msd{2.38}{0.00}              & \msd{\underline{99.29}}{0.00}
      & \msd{17.56}{0.00}             & \msd{96.73}{0.00}
      & \msd{6.86}{0.00}              & \msd{98.35}{0.00}
      \\
    \rowgap
    OODD \cite{yang2025oodd}
      & \msd{3.82}{0.11}              & \msd{99.31}{0.02}
      & \msd{8.51}{0.17}              & \msd{98.61}{0.06}
      & \msd{12.37}{0.09}             & \msd{95.75}{0.04}
      & \msd{54.53}{1.27}             & \msd{86.24}{0.82}
      & \msd{19.81}{0.36}             & \msd{94.98}{0.21}
      \\
    \rowgap
    CoEvo \cite{tang2026cross}
      & \msd{4.91}{0.34}              & \msd{98.42}{0.06}
      & \msd{3.57}{0.03}              & \msd{99.04}{0.01}
      & \msd{\underline{2.00}}{0.09}  & \msd{\underline{99.29}}{0.01}
      & \msd{\underline{16.42}}{0.15} & \msd{\underline{96.82}}{0.03}
      & \msd{\underline{6.72}}{0.09}  & \msd{\underline{98.39}}{0.02}
      \\
    \rowgap
    TANL \cite{zhang2026activation}
      & \msd{\underline{0.07}}{0.01}  & \msd{\textbf{99.98}}{0.00}
      & \msd{\underline{1.44}}{0.05}  & \msd{\underline{99.70}}{0.02}
      & \msd{12.84}{0.47}             & \msd{97.20}{0.02}
      & \msd{22.96}{0.94}             & \msd{95.76}{0.17}
      & \msd{9.32}{0.28}              & \msd{98.16}{0.05}
      \\
    \rowgap
    CAMP (Proposed)
      & \msd{\textbf{0.06}}{0.04}     & \msd{\underline{99.97}}{0.02}
      & \msd{\textbf{0.13}}{0.03}     & \msd{\textbf{99.96}}{0.02}
      & \msd{\textbf{0.52}}{0.02}     & \msd{\textbf{99.70}}{0.02}
      & \msd{\textbf{13.35}}{0.59}    & \msd{\textbf{97.51}}{0.06}
      & \msd{\textbf{3.52}}{0.16}     & \msd{\textbf{99.29}}{0.03}
      \\
    \bottomrule
  }
\end{wtable}

\begin{wtable}[tb]
  \centering
  \caption{Per-dataset results of CAMP and comparison methods on the CIFAR-100 benchmark of OpenOOD, with CIFAR-10 and TinyImageNet as near-OOD datasets and MNIST, SVHN, Textures, and Places365 as far-OOD datasets (\%).
    Each value is the mean over three random seeds, with the standard deviation in parentheses. ``Average'' reports the mean across datasets within each OOD group.
    Bold and underlined values indicate the best and second-best results in each column, respectively.
    Lower FPR@95 and higher AUROC indicate better performance.}
  \label{tab:B3}
  \footnotesize\setlength{\tabcolsep}{3pt}
  \fittwo{lcccccc}{
    \toprule
    \multirow{3}{*}{Method}
      & \multicolumn{6}{c}{Near-OOD}
      \\
    \cmidrule(lr){2-7}
      & \multicolumn{2}{c}{CIFAR-10}
      & \multicolumn{2}{c}{TinyImageNet}
      & \multicolumn{2}{c}{Average}
      \\
    \cmidrule(lr){2-3} \cmidrule(lr){4-5} \cmidrule(lr){6-7}
      & FPR@95$\downarrow$            & AUROC$\uparrow$
      & FPR@95$\downarrow$            & AUROC$\uparrow$
      & FPR@95$\downarrow$            & AUROC$\uparrow$
      \\
    \midrule
    \multicolumn{7}{c}{\textit{Zero-shot methods}} \\
    MCM \cite{ming2022delving}
      & \msd{73.67}{0.00}             & \msd{72.40}{0.00}
      & \msd{81.17}{0.00}             & \msd{64.90}{0.00}
      & \msd{77.42}{0.00}             & \msd{68.65}{0.00}
      \\
    \rowgap
    NegLabel \cite{jiang2024negative}
      & \msd{79.67}{0.00}             & \msd{66.37}{0.00}
      & \msd{75.38}{0.00}             & \msd{77.45}{0.00}
      & \msd{77.52}{0.00}             & \msd{71.91}{0.00}
      \\
    \rowgap
    CSP \cite{chen2024conjugated}
      & \msd{77.23}{0.00}             & \msd{66.01}{0.00}
      & \msd{71.50}{0.00}             & \msd{78.39}{0.00}
      & \msd{74.37}{0.00}             & \msd{72.20}{0.00}
      \\
    \midrule
    \multicolumn{7}{c}{\textit{Test-time methods}} \\
    AdaNeg \cite{zhang2024adaneg}
      & \msd{\underline{71.93}}{0.00} & \msd{72.48}{0.00}
      & \msd{70.91}{0.00}             & \msd{82.66}{0.00}
      & \msd{71.42}{0.00}             & \msd{\underline{77.57}}{0.00}
      \\
    \rowgap
    OODD \cite{yang2025oodd}
      & \msd{81.91}{0.02}             & \msd{67.26}{0.03}
      & \msd{82.71}{0.47}             & \msd{71.16}{0.04}
      & \msd{82.31}{0.23}             & \msd{69.21}{0.03}
      \\
    \rowgap
    CoEvo \cite{tang2026cross}
      & \msd{73.01}{0.24}             & \msd{71.78}{0.03}
      & \msd{\underline{69.45}}{0.39} & \msd{\underline{82.83}}{0.05}
      & \msd{\underline{71.23}}{0.31} & \msd{77.31}{0.04}
      \\
    \rowgap
    TANL \cite{zhang2026activation}
      & \msd{72.23}{0.29}             & \msd{\underline{73.22}}{0.06}
      & \msd{77.28}{0.53}             & \msd{73.57}{0.23}
      & \msd{74.76}{0.37}             & \msd{73.40}{0.14}
      \\
    \rowgap
    CAMP (Proposed)
      & \msd{\textbf{54.08}}{0.81}    & \msd{\textbf{88.22}}{0.13}
      & \msd{\textbf{56.44}}{3.50}    & \msd{\textbf{88.04}}{0.62}
      & \msd{\textbf{55.26}}{1.89}    & \msd{\textbf{88.13}}{0.31}
      \\
    \midrule
  }{lcccccccccc}{
    \multirow{3}{*}{Method}
      & \multicolumn{10}{c}{Far-OOD}
      \\
    \cmidrule(lr){2-11}
      & \multicolumn{2}{c}{MNIST}
      & \multicolumn{2}{c}{SVHN}
      & \multicolumn{2}{c}{Textures}
      & \multicolumn{2}{c}{Places365}
      & \multicolumn{2}{c}{Average}
      \\
    \cmidrule(lr){2-3} \cmidrule(lr){4-5} \cmidrule(lr){6-7} \cmidrule(lr){8-9} \cmidrule(lr){10-11}
      & FPR@95$\downarrow$            & AUROC$\uparrow$
      & FPR@95$\downarrow$            & AUROC$\uparrow$
      & FPR@95$\downarrow$            & AUROC$\uparrow$
      & FPR@95$\downarrow$            & AUROC$\uparrow$
      & FPR@95$\downarrow$            & AUROC$\uparrow$
      \\
    \midrule
    \multicolumn{11}{c}{\textit{Zero-shot methods}} \\
    MCM \cite{ming2022delving}
      & \msd{16.82}{0.00}             & \msd{93.61}{0.00}
      & \msd{22.29}{0.00}             & \msd{92.27}{0.00}
      & \msd{83.06}{0.00}             & \msd{69.51}{0.00}
      & \msd{92.30}{0.00}             & \msd{55.55}{0.00}
      & \msd{53.62}{0.00}             & \msd{77.74}{0.00}
      \\
    \rowgap
    NegLabel \cite{jiang2024negative}
      & \msd{41.61}{0.00}             & \msd{80.74}{0.00}
      & \msd{53.30}{0.00}             & \msd{85.76}{0.00}
      & \msd{64.92}{0.00}             & \msd{85.67}{0.00}
      & \msd{90.28}{0.00}             & \msd{59.74}{0.00}
      & \msd{62.53}{0.00}             & \msd{77.98}{0.00}
      \\
    \rowgap
    CSP \cite{chen2024conjugated}
      & \msd{32.82}{0.00}             & \msd{80.47}{0.00}
      & \msd{50.10}{0.00}             & \msd{74.65}{0.00}
      & \msd{\textbf{49.79}}{0.00}    & \msd{\textbf{92.29}}{0.00}
      & \msd{80.91}{0.00}             & \msd{69.69}{0.00}
      & \msd{53.41}{0.00}             & \msd{79.27}{0.00}
      \\
    \midrule
    \multicolumn{11}{c}{\textit{Test-time methods}} \\
    AdaNeg \cite{zhang2024adaneg}
      & \msd{16.44}{0.00}             & \msd{93.13}{0.00}
      & \msd{16.76}{0.00}             & \msd{95.15}{0.00}
      & \msd{56.92}{0.00}             & \msd{90.02}{0.00}
      & \msd{74.91}{0.00}             & \msd{79.65}{0.00}
      & \msd{41.26}{0.00}             & \msd{89.49}{0.00}
      \\
    \rowgap
    OODD \cite{yang2025oodd}
      & \msd{31.66}{0.12}             & \msd{89.65}{0.07}
      & \msd{47.15}{0.19}             & \msd{90.14}{0.04}
      & \msd{75.87}{0.36}             & \msd{80.59}{0.06}
      & \msd{99.69}{0.02}             & \msd{41.46}{0.05}
      & \msd{63.59}{0.10}             & \msd{75.46}{0.02}
      \\
    \rowgap
    CoEvo \cite{tang2026cross}
      & \msd{18.79}{0.67}             & \msd{93.70}{0.21}
      & \msd{17.82}{0.43}             & \msd{95.52}{0.08}
      & \msd{\underline{52.82}}{0.47} & \msd{\underline{91.72}}{0.04}
      & \msd{75.22}{3.89}             & \msd{81.13}{0.92}
      & \msd{41.16}{0.94}             & \msd{90.52}{0.18}
      \\
    \rowgap
    TANL \cite{zhang2026activation}
      & \msd{\underline{0.30}}{0.02}  & \msd{\textbf{99.88}}{0.01}
      & \msd{\underline{3.76}}{0.09}  & \msd{\underline{99.05}}{0.02}
      & \msd{73.87}{0.41}             & \msd{86.59}{0.10}
      & \msd{\underline{61.19}}{1.07} & \msd{\underline{83.84}}{0.76}
      & \msd{\underline{34.78}}{0.16} & \msd{\underline{92.34}}{0.16}
      \\
    \rowgap
    CAMP (Proposed)
      & \msd{\textbf{0.24}}{0.07}     & \msd{\underline{99.87}}{0.03}
      & \msd{\textbf{0.75}}{0.01}     & \msd{\textbf{99.62}}{0.03}
      & \msd{65.25}{2.38}             & \msd{89.41}{0.62}
      & \msd{\textbf{44.26}}{0.55}    & \msd{\textbf{91.11}}{0.10}
      & \msd{\textbf{27.63}}{0.70}    & \msd{\textbf{95.00}}{0.17}
      \\
    \bottomrule
  }
\end{wtable}
  \end{appendices}

\end{document}